\documentclass[10pt,twocolumn,letterpaper]{article}

\usepackage[pagenumbers]{cvpr} %

\usepackage{multirow}
\usepackage{algorithm}
\usepackage{algpseudocode}
\usepackage{colortbl}
\newcommand{\ours}{AudioMixdown\xspace}       %
\newcommand{\sfx}{SFX\xspace}

\newcommand{\vtwoa}{V2A\xspace}
\newcommand{\vttwoa}{VT2A\xspace}
\newcommand{\vstud}{v_\theta}
\newcommand{\vteach}[1]{v_{\phi_{#1}}}

\definecolor{cvprblue}{rgb}{0.21,0.49,0.74}
\usepackage[pagebackref,breaklinks,colorlinks,allcolors=cvprblue]{hyperref}

\title{AudioMixdown: Specialize with Multi-Reward RL, Then Distill into One Video-to-Audio Generative Model}

\author{%
  Sichen Zhu$^{1}$\thanks{Work done during internship at Dolby Laboratories.}\qquad Leslie Famularo$^{2}$\qquad Andrea Fanelli$^{2}$\\[0.3em]
  {\normalsize $^{1}$Georgia Institute of Technology\qquad $^{2}$Dolby Laboratories}\\[0.3em]
  {\normalsize Project page: \url{https://sichenzhu.github.io/audiomixdown}}%
}

\begin{document}
\maketitle
\begin{abstract}
Reinforcement learning (RL) with reward models improves pretrained image and video generative models, but a general-purpose video-to-audio (V2A) generative model must serve various audio domains that may disagree on what to reward.
Some rewards apply to only one audio domain. A shared reward can be valued in opposite directions in different domains. Domains also need different amounts of RL training.
We introduce \ours, a post-training recipe built on this observation and the final video-to-audio model it produces.
We train one expert per audio domain from the same pretrained weights, each with diffusion RL on its own mix of general and domain-specific rewards, and keep a checkpoint at its own step.
We then distill the domain experts into a single student model by routed on-policy distillation: the student generates its own samples and, at every sampler timestep, matches the velocity of the expert for each sample's domain.
In our experiments, the distilled model preserves most of the experts' gains in their domains, resulting in a unified model that improves on the base model in every expert's audio domain.
We apply the proposed recipe to AudioX for sound effects, instrument music, and background music video-to-audio generation, exploring an effective recipe to keep RL affordable on the 2.2B-parameter model.
The resulting \ours model improves on its base model on almost every metric in each input mode, including metrics never used as rewards, and outperforms PrismAudio, the prior RL-trained video-to-audio model, on most evaluation metrics.
\end{abstract}

\vspace{-1em}
\section{Introduction}
\label{sec:intro}

\begin{figure*}[t]
  \centering
  \includegraphics[width=\textwidth]{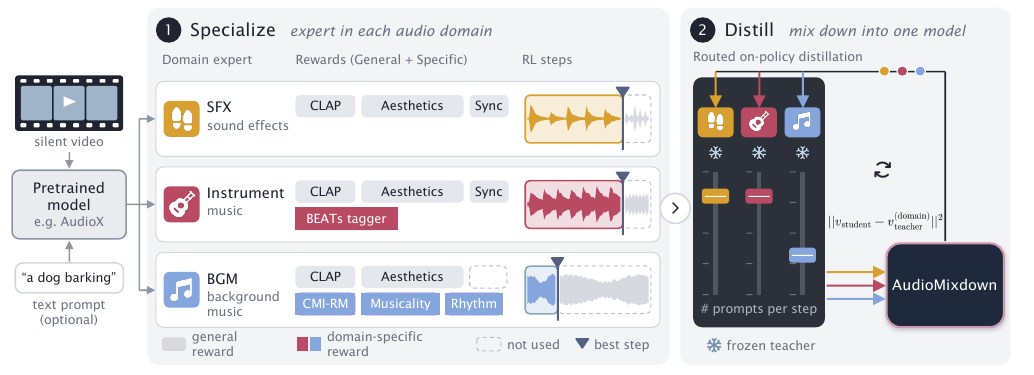}
  \caption{\textbf{\ours: specialize, then distill.} Step 1: one RL expert per audio domain, each trained from the same pretrained model on its own domain-specific data with its own mix of general and domain-specific rewards and stopped at a domain-specific step. Step 2: a single student, the \ours model, trained on samples from multiple audio categories, each supervised by the frozen expert (teacher) for each domain.}
  \vspace{-1.2em}
  \label{fig:teaser}
\end{figure*}

Conditioned on silent video and text prompts, audio generative models have moved from category-specific Foley models to more general omni-models that can generate different audio types~\cite{cheng2025mmaudio,tian2025audiox,liu2025thinksound,shan2025hunyuanvideofoley}.
Pretraining on large audio-visual corpora allows the generation of plausible audio for many scenes, but it does not directly optimize what a user checks: whether the sound matches the description, whether it is clean, whether it follows the scene, etc.
Reward fine-tuning with RL has become a common way to close this gap in image and video generation~\cite{black2024ddpo,liu2025flowgrpo,xue2025dancegrpo,zheng2025diffusionnft}, and PrismAudio~\cite{liu2026prismaudio} has brought it to V2A generation with a single model trained on multiple rewards.

RL for V2A models is particularly challenging because it must balance different, potentially competing reward objectives across different audio domains. We identify three key challenges, which we discuss below.
\emph{Which rewards to apply.}
Some reward models only make sense in one domain: an audio tagger can check that a performance features the instrument of the original recording, and a music reward model can judge whether a score fits a scene description, but neither says anything useful about a door slam.
\emph{How a shared reward is read.}
Even general-purpose aesthetic evaluators require domain-specific optimization, as the same perceptual characteristics may be desirable in one audio domain but undesirable in another.
For example, production complexity is a defect in isolated sound effects but desirable in background music. Accordingly, we penalize production complexity for sound effects and reward it for background music.
\emph{How long to optimize.}
Domains also need different amounts of training: we stop the BGM expert after 100 steps and the \sfx and instrument-music experts after 300.

These disagreements make a single joint RL run across all domains ill-suited: it has to keep every reward model in memory, find the optimal weighted combination of different rewards, and stop at the same step for every domain (\cref{sec:discussion}). 
Cascade RL trains the domains one after another, with each stage starting from the previous stage's model. Each stage sees only its own domain's prompts and reward, so it is not guaranteed that later RL stages preserve the earlier domains' gains.

Inspired by DiffusionOPD~\cite{li2026diffusionopd} and Qwen-Image-2.0-RL~\cite{xu2026qwenimagerl}, we propose \ours, which first specializes, then distills (\cref{fig:teaser}).
During specialization, we fine-tune a pretrained V2A model once per audio domain with an off-the-shelf diffusion RL algorithm: each expert optimizes its own mix of general rewards (aesthetics, text--audio semantics, and/or synchronization) and domain-specific ones on its own domain-specific data, and each expert is stopped at its own step.
During distillation, we unify the experts by \emph{routed on-policy distillation}: the student generates its own samples and, at each sampling timestep, learns to match the velocity predicted by the frozen domain-specific expert on their noised versions.
Training on its own generated samples keeps the student's training inputs close to what it generates at test time~\cite{ross2011dagger,agarwal2024gkd,li2026diffusionopd}. Routing ensures each expert supervises only prompts from its own domain.
Our experts are specialized by audio domain, each with its own training data, reward composition, domain-specific interpretation of shared rewards, and training duration. This specialization allows each expert to optimize independently, and the expert schedule balances the domains during distillation.

We instantiate \ours on AudioX~\cite{tian2025audiox}, an open, general-purpose V2A model, for sound effects (\sfx), instrument music (INS) and background music (BGM) generation. The resulting student model is the \ours model.
Since rollout generation dominates the computational cost of RL for a 2.2B-parameter model, we improve training efficiency by adopting a fewer-step deterministic sampler and training without guidance. These design choices are informed by preliminary experiments that are substantially less expensive than a full RL training run (\cref{sec:rl-recipe}).
As part of this work, we do not train dedicated experts for speech or singing voice, whose intelligibility depends on linguistic and musical information, such as words, lyrics, and melody, that cannot be reliably inferred from video and short text captions alone (\cref{sec:discussion}). We still include these categories in our evaluation to assess how expert consolidation affects audio domains without dedicated experts (supplementary).

On VidAudio-Bench~\cite{zhang2026vidaudiobench}, the \ours model improves on its base model on most metrics reported in \cref{tab:main} across both video-to-audio (V2A) and video-text-to-audio (VT2A) modes, including held-out metrics and the proportion of clips containing unwanted speech or singing. It also outperforms PrismAudio on most metrics.

Our contributions can be summarized as follows:
\begin{itemize}
  \item We propose \ours, a specialize-then-distill recipe that trains multi-reward RL experts per audio domain, stops each expert at its own training step, and then consolidates them into a single model using routed on-policy distillation.
  \item The resulting \ours model, a post-trained version of AudioX optimized for sound effects, instrument music, and background music generation, outperforms the base model and the prior RL model on most metrics. We also present the rollout and guidance strategies that make RL computationally efficient.
\end{itemize}

\vspace{-0.5em}
\section{Related Work}
\label{sec:related}

\paragraph{Video-to-audio generation.}
Early V2A models generated audio for a fixed set of categories or from visual features alone~\cite{iashin2021specvqgan,sheffer2023im2wav,luo2023difffoley}.
Current models are large latent diffusion or flow-matching transformers conditioned on video and text prompts.
MMAudio~\cite{cheng2025mmaudio} trains jointly on audio--visual and audio--text data with a synchronization module built on Synchformer~\cite{iashin2024synchformer} features; AudioX~\cite{tian2025audiox} is a unified ``anything-to-audio'' diffusion transformer; ThinkSound~\cite{liu2025thinksound} adds chain-of-thought reasoning from a multimodal LLM; HunyuanVideo-Foley~\cite{shan2025hunyuanvideofoley} scales training data and adds representation alignment. Kling-Foley~\cite{wang2025klingfoley} adds visual-semantic and synchronization modules to a multimodal diffusion transformer.
For background music, VIBE~\cite{bhosale2026vibe} generates music from video and text instructions with rewards for musical constraints, musicality and multimodal alignment.

\vspace{-1em}
\paragraph{Reward fine-tuning of diffusion and flow models.}
Policy-gradient methods treat the denoising chain as a Markov decision process~\cite{black2024ddpo,fan2023dpok}. Flow-GRPO~\cite{liu2025flowgrpo} and DanceGRPO~\cite{xue2025dancegrpo} adapt GRPO~\cite{shao2024deepseekmath} to flow models by replacing the deterministic sampler with a stochastic one. Preference methods optimize offline pairs~\cite{wallace2024diffusiondpo}.
DiffusionNFT~\cite{zheng2025diffusionnft} instead optimizes the forward process and needs neither likelihoods nor a stochastic sampler, enabling efficient rollouts with a deterministic ODE sampler.
How to handle classifier-free guidance during RL is an open design question. The Qwen-Image-2.0-RL report~\cite{xu2026qwenimagerl} compares guidance in rollout and training, in neither, and in rollout only.
In audio, GRPO has been studied for text-to-audio generation~\cite{gu2026t2agrpo}, and PrismAudio~\cite{liu2026prismaudio} is, to our knowledge, the only released general-purpose video-to-audio model trained with RL: one model optimized with Fast-GRPO on a single combination of semantic, temporal, aesthetic, and spatial rewards.
Instead, we optimize each audio domain independently, using domain-specific reward functions and training durations, before consolidating the resulting experts into a single model through distillation.

\vspace{-1em}
\paragraph{Combining specialized models.}
Weight averaging~\cite{wortsman2022soups}, task arithmetic~\cite{ilharco2023taskarithmetic} and interference-aware merging~\cite{yadav2023ties} combine fine-tuned models without training. Reward soups~\cite{rame2023rewardedsoups} interpolate policies fine-tuned on different rewards.
These methods degrade when the fine-tuning directions conflict.
Knowledge and policy distillation~\cite{hinton2015distilling,rusu2016policy,parisotto2016actormimic,teh2017distral} trains one student from one or several teachers, and on-policy distillation (OPD) trains it on its own samples to avoid the mismatch between teacher-generated training data and student-generated test data~\cite{ross2011dagger,agarwal2024gkd,gu2024minillm}.
DiffusionOPD~\cite{li2026diffusionopd} consolidates independently trained text-to-image teachers into a single student through OPD along the student's own sampling trajectories. However, unlike our domain-specific experts, its teachers specialize in capabilities within a shared image domain (compositional alignment, text rendering and aesthetics).
Qwen-Image-2.0-RL~\cite{xu2026qwenimagerl} also distills a text-to-image generation teacher and an image-editing teacher into one unified student model.

\vspace{-0.5em}
\section{Method}
\label{sec:method}

In this section, we introduce our domain-specific experts (\cref{sec:experts}) and the routed on-policy distillation that consolidates them (\cref{sec:opd}). We also discuss the rollout and guidance choices that keep RL for a large generative model computationally efficient (\cref{sec:rl-recipe}). Finally,
\Cref{sec:setup} describes the implementation of our approach on AudioX, a pretrained flow-matching video-to-audio model~\cite{tian2025audiox}.

\subsection{Preliminaries}
\label{sec:prelim}

\paragraph{Base generator.}
We start from a pretrained model that generates an audio latent $x_0$ given a condition $c$: video features and/or a text prompt.
Its forward process is $x_t=\alpha_t x_0+\sigma_t\epsilon$ with $\epsilon\sim\mathcal{N}(0,I)$ and $t\in[0,1]$, and the network $\vstud(x_t,t,c)$ predicts a velocity from which the clean latent is recovered linearly, $\hat x_0=a_t x_t-b_t\,\vstud(x_t,t,c)$.
For rectified flow, $a_t=1$ and $b_t=t$; for the cosine $v$-prediction schedule of our base model, $\alpha_t=\cos(\pi t/2)$, $\sigma_t=\sin(\pi t/2)$, $a_t=\alpha_t$ and $b_t=\sigma_t$.
Classifier-free guidance (CFG)~\cite{ho2022cfg} with scale $s$ uses $v_u+s(v_c-v_u)$, where $v_c$ and $v_u$ are the predictions with the condition and with null conditioning. $s=\text{CFG} =1$ means no extra guidance in addition to the condition.

\vspace{-1em}
\paragraph{DiffusionNFT.}
DiffusionNFT~\cite{zheng2025diffusionnft} performs online RL on the forward process.
For each prompt $c$ it samples a group of $K$ outputs $\{x_0^k\}$ from the current policy, which also serves as the old policy $v_{\text{old}}$, and scores them with a reward $R$.
The advantage $A_k=(R_k-\bar R_c)/s_R$ subtracts the group mean $\bar R_c$ and divides by the standard deviation $s_R$ of all rewards in the batch. Then it is clipped to $[-A_{\max},A_{\max}]$ and mapped to an optimality weight $o_k=\tfrac12+A_k/(2A_{\max})\in[0,1]$.
With a mixing coefficient $\beta$, DiffusionNFT defines a positive and an implicit negative policy,
\begin{equation}
  v^{+}_\theta=(1-\beta)\,v_{\text{old}}+\beta\,\vstud,\qquad
  v^{-}_\theta=(1+\beta)\,v_{\text{old}}-\beta\,\vstud,
  \label{eq:nft-policies}
\end{equation}
re-noises each sample, $x_t^k=\alpha_t x_0^k+\sigma_t\epsilon$, and reconstructs it with both policies, $\hat x_0^{\pm}=a_t x_t^k-b_t\,v^{\pm}_\theta(x_t^k,t,c)$.
The training loss is
{\small
\begin{equation}
  \mathcal{L}_{\text{NFT}}=\mathbb{E}_{k,t,\epsilon}\Big[\,o_k\,\frac{\|\hat x_0^{+}-x_0^k\|^2}{w^{+}}+(1-o_k)\,\frac{\|\hat x_0^{-}-x_0^k\|^2}{w^{-}}\Big],
  \label{eq:nft}
\end{equation}
}
where $w^{\pm}$ is the mean absolute reconstruction error of each term without gradient, acting as adaptive per-sample normalization~\cite{zheng2025diffusionnft}.
High-reward samples pull the policy toward reconstructing them and low-reward samples push it away.
We evaluate the loss at all timesteps of the rollout sampler.

\subsection{Specialize: multi-reward RL experts}
\label{sec:experts}

We train one expert per domain $d\in\{\textsc{sfx},\textsc{ins},\textsc{bgm}\}$ from the same base model's pretrained weights, each on its own data with its own optimized rewards $R_d$ (\cref{tab:rewards}).
Each domain-expert training combines \emph{general} rewards with \emph{domain-specific} rewards.

\begin{table}[!h]
  \centering
  \setlength{\tabcolsep}{2.5pt}
  \resizebox{0.92\columnwidth}{!}{%
  \begin{tabular}{@{}llll@{}}
    \toprule
    & \sfx & Instrument Music & BGM \\
    \midrule
    Data Source & VisualSound~\cite{viertola2025visualsound} & VisualSound~\cite{viertola2025visualsound} & FineVideo~\cite{farre2024finevideo} \\
    Clips & 31,707 & 22,196 & 12,642 \\
    Total Hours &87.9 &61.7 &35.1 \\
    \midrule
    \rowcolor{gray!15} \multicolumn{4}{@{}l}{\emph{General rewards (weight)}} \\
    Aesthetics & CE,CU,PQ,$1{-}$PC (2) & CE,CU,PQ (1) & weighted sum (2) \\
    Semantics & MS-CLAP (4) & MS-CLAP (4) & MS-CLAP (0.5) \\
    Sync & Synchformer (1) & Synchformer (1) & -- \\
    \midrule
    \rowcolor{gray!15} \multicolumn{4}{@{}l}{\emph{Domain-specific rewards (weight)}} \\
    & & & CMI-RM (6) \\
    & -- & BEATs tagger (4)  & musicality (1) \\
    & & & rhythm (0.5) \\
    \midrule
    Scaling & $[0,1]$ & $[0,1]$ & calibrated $z$-scores \\
    Expert step & 300 & 300 & 100 \\
    \bottomrule
  \end{tabular} }
  \caption{\textbf{Domain experts.} Each expert is trained from the base model on its own data with its own mix of general and domain-specific rewards. The aesthetic terms are Audiobox Aesthetics axes. The BGM weighted sum of aesthetics is $0.4\,$CE$+0.2\,$PQ$+0.2\,$CU$+0.2\,$PC.}
  \label{tab:rewards}
  \vspace{-1.5em}
\end{table}

\vspace{-1em}
\paragraph{General rewards.}
\emph{1) Aesthetics}. Audiobox Aesthetics~\cite{tjandra2025audiobox} predicts, from the audio alone (16\,kHz mono, 10\,s windows), content enjoyment (CE), content usefulness (CU), production quality (PQ) and production complexity (PC), each on a 1--10 scale.
Complexity is read differently per domain: the \sfx reward uses $1-\text{PC}$, since a clean, isolated event is preferable; the BGM reward assigns a positive weight to PC to encourage the richness and complexity expected of background music; the instrument-music reward leaves PC out altogether.
\emph{2) Semantics}. The alignment is captured by the cosine similarity between the MS-CLAP~\cite{elizalde2024msclap} embeddings of the generated audio and of a text. The text is the clip's class label for \sfx and instrument music, or the window's scene description for BGM.
\emph{3) Synchronization}. Synchformer~\cite{iashin2024synchformer} classifies the offset between the first 9\,s of audio and video into 21 classes from $-2$ to $2$\,s, and the reward is set to be $1-\mathbb{E}|\Delta|/\Delta_{\max}$, where the expectation is computed over the predicted offset distribution and $\Delta_{\max}=2$\,s.
BGM has no synchronization term because the music has no on-screen source.

\vspace{-1em}
\paragraph{Domain-specific rewards.}
\emph{Instrument music}. BEATs~\cite{chen2023beats} is a self-supervised audio encoder for discrete acoustic tokens. Fine-tuned on AudioSet~\cite{gemmeke2017audioset}, the BEATs tagger outputs multi-label predictions on AudioSet's 527 classes. AudioSet provides an ontology tree that organizes sound events in a hierarchy that we can map our training data labels to, \eg ``playing acoustic guitar'' (a VGGSound label) can be mapped to the following hierarchical ontology defined in AudioSet: \textsc{\{Acoustic guitar $\to$ Guitar $\to$ Plucked string instrument $\to$ Musical instrument\}}. We select in total 56 AudioSet instrument classes as our instrumental-music family, from the root class \textsc{Musical instrument} to leaf classes of individual instruments and ensembles (\eg \textsc{Cello, Drum kit, Orchestra}).
The reward score is $g\,(0.7\,s_{\text{inst}}+0.3\,s_{\text{fam}})$, where $s_{\text{inst}}$ is one minus the mean Jensen--Shannon divergence with base-2 logarithms between the generated and reference audio's probabilities of the instrument classes output by the BEATs tagger. $s_{\text{fam}}$ is calculated in the same way for the family probability, which is defined as the highest probability among all 56 instrument classes. The gate $g=\min(p^{\text{gen}}_{\text{fam}}/p^{\text{ref}}_{\text{fam}},1)$ lowers the score when the generated audio is less clearly instrumental music than the original (detailed calculation in the supplementary).

\emph{BGM}. The main reward term comes from CMI-RM~\cite{ma2026cmirewardbench}, a music reward model that, given the music and the window's scene description, outputs a text--music alignment score and a text-independent music quality score. We standardize both and average them.
Another BGM term is the musicality score (MS) of VidAudio-Bench~\cite{zhang2026vidaudiobench}, computed on a Basic Pitch~\cite{bittner2022basicpitch} transcription, which favors a rhythmic pattern that repeats regularly (groove similarity~\cite{wu2020jazztransformer}), notes concentrated on few pitch classes rather than spread out (pitch-class entropy~\cite{wu2020jazztransformer}), and fewer silent beats (empty-beat rate~\cite{dong2018pypianoroll}).
The third BGM term is a rhythmic synchronization score (rhythm)~\cite{zhang2026vidaudiobench}, which favors music whose loudness rises and falls with the video motion. Reward calculations are deferred to the supplementary.

\vspace{-1em}
\paragraph{Scaling and weights.}
For \sfx and instrument music, every reward component is mapped to $[0,1]$ and the weighted sum is divided by the sum of the weights, so $R_d\in[0,1]$:
{\small 
\begin{align}
  R_{\textsc{sfx}}&=\tfrac{1}{7}\big(4\,\text{MSCLAP}+2\,\text{AB}_{\textsc{sfx}}+\text{Sync}\big),\label{eq:r-sfx}\\
  R_{\textsc{ins}}&=\tfrac{1}{10}\big(4\,\text{BEATs}+4\,\text{MSCLAP}+\text{AB}_{\textsc{ins}}+\text{Sync}\big),\label{eq:r-ins}
\end{align} }%
where $\text{AB}_{\textsc{sfx}}$ averages CE, CU, PQ and $1-\text{PC}$ and $\text{AB}_{\textsc{ins}}$ averages CE, CU and PQ.
CMI-RM has no fixed range, so for BGM every term is standardized on its raw scale, $z=(r-\mu)/\sigma$, with constants fixed once on a calibration set, and the terms are averaged with weights:
{\small
\begin{equation}
  R_{\textsc{bgm}}=\tfrac{1}{10}\big(6\,z_{\text{CMI}}+2\,z_{\text{AB}_{\textsc{bgm}}}+z_{\text{MS}}+\tfrac{1}{2}\,z_{\text{MSCLAP}}+\tfrac{1}{2}\,z_{\text{rhythm}}\big).
  \label{eq:r-bgm}
\end{equation} }%
The calibration set has 480 training windows, one per video, from the BGM expert's training data, FineVideo~\cite{farre2024finevideo}. Each is scored with its real soundtrack, a mismatched soundtrack from another window, and the base model's outputs. $\mu$ and $\sigma$ are taken over the real soundtracks and the base-model outputs (supplementary).

\subsection{Distill: routed on-policy distillation}
\label{sec:opd}

The experts share the base model's architecture and differ only in their fine-tuned weights.
We want one student $\vstud$ that behaves like expert $\phi_d$ on prompts of domain $d$.

\vspace{-1em}
\paragraph{Objective.}
Each training prompt $c_i$ carries the label $d_i$ of the domain its clip comes from.
At every step the student generates $K$ samples per prompt with the rollout sampler at $\text{CFG} =1$, and the loss is evaluated on noised versions of these samples at each sampler timestep, the same training states as in DiffusionNFT (Algorithm~\ref{alg:opd}):
\begin{equation}
  \mathcal{L}_{\text{OPD}}=\mathbb{E}_{i,k,t,\epsilon}\Big[\big\|\vstud(x_t^{ik},t,c_i)-\vteach{d_i}(x_t^{ik},t,c_i)\big\|^2\Big],
  \label{eq:opd}
\end{equation}
where $x_t^{ik}=\alpha_t x_0^{ik}+\sigma_t\epsilon$ and $x_0^{ik}$ is the student's own sample.
The experts are frozen and queried at $\text{CFG}=1$, as they were trained.
Since training samples are generated by the student, supervision is applied directly to its own generated outputs, which evolve as the student improves.
We evaluate the loss on forward-noised versions of the student's final samples, the training states of DiffusionNFT, as distribution-matching distillation does with generator outputs~\cite{yin2024dmd}.
This keeps the distillation on the same states and pipeline as the RL stage.
Routing gives every sample exactly one teacher, so, for example, the \sfx expert never supervises music prompts.

\vspace{-1em}
\paragraph{Expert schedule.}
Every step draws a fixed number of prompts for each active domain, so the domain mix does not depend on dataset sizes, and since the loss averages over samples, these per-domain quotas set the relative weight of the experts in the objective.
Which experts are active, and with which quotas, can change during distillation: an expert can be switched on or off while the others continue.
As for the expert steps, we choose this schedule for the best result of the final model (\cref{sec:setup}).
Within each domain, a quarter of the prompts replace the clip's label or description with a variant of generic instructions (\eg ``Generate realistic sound effects that match the video.'' or ``Background music fitting the scene.''), so that the student also learns from category-only prompts, which the experts never saw in training. The generic instructions only appear during the distillation stage.

\begin{algorithm}[t]
  \caption{Routed on-policy distillation (one step)}
  \label{alg:opd}
  \footnotesize
  \begin{algorithmic}[1]
    \Require student $\theta$, frozen experts $\{\phi_d\}$, per-domain quotas $\{n_d\}$, samples per prompt $K$
    \State Draw $n_d$ prompts $(c_i,d_i)$ from each domain $d$
    \State $x_0^{ik}\gets\text{Sample}(\vstud,c_i)$ for $k=1..K$ \Comment{rollout sampler, $\text{CFG}=1$}
    \For{each sampler timestep $t$}
      \State $x_t^{ik}\gets\alpha_t x_0^{ik}+\sigma_t\epsilon$
      \State $\ell\mathrel{+}=\|\vstud(x_t^{ik},t,c_i)-\vteach{d_i}(x_t^{ik},t,c_i)\|^2$
    \EndFor
    \State Update $\theta$ with $\nabla_\theta\,\ell$
  \end{algorithmic}
\end{algorithm}

\subsection{Keeping RL affordable}
\label{sec:rl-recipe}

Rollouts dominate the cost of both stages, and the RL objective leaves several choices open that strongly affect this cost. Here we discuss several key approaches to keeping RL affordable while maintaining performance gains.

\vspace{-1em}
\paragraph{Rollout sampler.}
Likelihood-based methods such as Flow-GRPO~\cite{liu2025flowgrpo} need a stochastic sampler because they score each denoising transition; a forward-process objective such as DiffusionNFT only needs the final samples.
We therefore roll out with the cheapest deterministic sampler whose outputs match the model's default sampler on the reward and evaluation models. Rollout diversity then comes from the initial noise.

\vspace{-1em}
\paragraph{Guidance.}
With $\text{CFG} > 1$, each guided pass costs two network evaluations.
We roll out and train without guidance ($\text{CFG} =1$) and apply CFG only at inference.
In preliminary single-reward runs, this raised the reward about three times as fast as training at CFG 7 over the first 200 steps.
Neither stage trains the unconditional branch, yet CFG at inference still improves the semantic alignment, synchronization and distribution metrics of the fine-tuned models, as it does for the base model.

\section{Experiments}
\label{sec:experiments}

\begin{table*}[t]
  \centering
  \setlength{\tabcolsep}{2.2pt}
  \resizebox{\textwidth}{!}{%
  \begin{tabular}{@{}l cccccc cccccc cccccc@{}}
    \toprule
     & \multicolumn{6}{c}{\sfx} & \multicolumn{6}{c}{Instrument Music} & \multicolumn{6}{c}{BGM} \\
    \cmidrule(lr){2-7}\cmidrule(lr){8-13}\cmidrule(lr){14-19}
    Model & Comp.$\uparrow$ & CLAP$\uparrow$ & DeSync (s)$\downarrow$ & IB$\uparrow$ & Vocal\%$\downarrow$ & AB$\uparrow$ & Comp.$\uparrow$ & MS $\uparrow$ & CLAP$\uparrow$ & DeSync (s)$\downarrow$ & IB$\uparrow$ & AB$\uparrow$ & Comp.$\uparrow$ & MS $\uparrow$ & CLAP$\uparrow$ & SFX\%$\downarrow$ & Vocal\%$\downarrow$ & AB$\uparrow$ \\
    \midrule
    \rowcolor{gray!15} \multicolumn{19}{@{}l}{\textit{(a) \vtwoa: video and a generic category prompt}} \\
    MMAudio~\cite{cheng2025mmaudio} & 0.858 & \underline{0.282} & \textbf{0.468} & \textbf{0.312} & 19.0 & 4.67 & 0.963 & 0.608 & 0.294 & \textbf{0.280} & \textbf{0.394} & 6.12 & 0.680 & 0.594 & 0.119 & 22.5 & 55.4 & 5.86 \\
    HunyuanVideo-Foley~\cite{shan2025hunyuanvideofoley} & 0.868 & 0.193 & 0.527 & \underline{0.298} & 29.0 & \underline{4.78} & \textbf{1.000} & 0.590 & 0.236 & 0.349 & \underline{0.369} & 6.28 & \textbf{0.991} & 0.581 & 0.166 & 14.7 & 34.6 & \textbf{7.09} \\
    ThinkSound~\cite{liu2025thinksound} & \textbf{0.917} & 0.218 & 0.586 & 0.207 & 8.2 & 4.54 & 0.984 & 0.593 & 0.284 & 0.291 & 0.334 & 6.08 & 0.918 & 0.593 & \underline{0.220} & 22.5 & 25.1 & 6.13 \\
    PrismAudio~\cite{liu2026prismaudio} & 0.655 & 0.121 & \underline{0.524} & 0.155 & 8.5 & 4.73 & 0.969 & \textbf{0.616} & 0.235 & \underline{0.281} & 0.267 & 6.16 & \underline{0.970} & 0.625 & 0.197 & 25.1 & 21.2 & 5.89 \\
    AudioX~\cite{tian2025audiox} & 0.838 & 0.239 & 1.003 & 0.232 & \underline{1.0} & 4.67 & 0.974 & 0.606 & \underline{0.295} & 0.988 & 0.348 & \underline{6.51} & 0.900 & \textbf{0.633} & 0.203 & \underline{12.6} & \textbf{1.7} & 6.05 \\
    \ours (ours) & \underline{0.880} & \textbf{0.285} & 0.880 & 0.255 & \textbf{0.5} & \textbf{5.53} & \underline{0.990} & \underline{0.611} & \textbf{0.309} & 0.848 & 0.357 & \textbf{6.58} & 0.957 & \underline{0.627} & \textbf{0.231} & \textbf{5.2} & \underline{2.2} & \underline{6.57} \\
    \midrule
    \rowcolor{gray!15} \multicolumn{19}{@{}l}{\textit{(b) \vttwoa: video and the scene caption}} \\
    MMAudio~\cite{cheng2025mmaudio} & 0.905 & \textbf{0.391} & \textbf{0.439} & \textbf{0.337} & 14.2 & 4.75 & 0.948 & 0.563 & 0.337 & \textbf{0.269} & \textbf{0.407} & 6.01 & 0.628 & 0.589 & 0.192 & 34.2 & 52.8 & 5.49 \\
    HunyuanVideo-Foley~\cite{shan2025hunyuanvideofoley} & \underline{0.932} & 0.328 & \underline{0.527} & \underline{0.331} & 16.2 & \underline{4.89} & 0.937 & 0.547 & 0.276 & 0.341 & \underline{0.384} & 6.04 & 0.554 & 0.549 & \textbf{0.232} & 50.6 & 60.6 & 5.45 \\
    ThinkSound~\cite{liu2025thinksound} & \textbf{0.943} & 0.308 & 0.566 & 0.243 & 5.8 & 4.65 & \textbf{0.974} & 0.591 & 0.335 & 0.316 & 0.370 & 6.27 & 0.667 & 0.566 & \underline{0.225} & 42.9 & 44.2 & 5.37 \\
    PrismAudio~\cite{liu2026prismaudio} & 0.868 & 0.278 & 0.572 & 0.229 & 6.8 & 4.77 & 0.953 & 0.593 & \textbf{0.340} & \underline{0.278} & 0.365 & \underline{6.31} & 0.701 & \underline{0.606} & 0.212 & 39.0 & 33.3 & 5.15 \\
    AudioX~\cite{tian2025audiox} & 0.927 & 0.329 & 0.913 & 0.285 & \underline{3.2} & 4.64 & 0.963 & \underline{0.606} & \underline{0.339} & 0.878 & 0.377 & 6.27 & \underline{0.753} & 0.592 & 0.210 & \underline{33.3} & \underline{29.4} & \underline{5.76} \\
    \ours (ours) & \underline{0.932} & \underline{0.353} & 0.837 & 0.292 & \textbf{2.2} & \textbf{5.43} & \underline{0.969} & \textbf{0.610} & 0.336 & 0.776 & \underline{0.384} & \textbf{6.46} & \textbf{0.931} & \textbf{0.622} & 0.179 & \textbf{22.1} & \textbf{18.6} & \textbf{6.82} \\
    \bottomrule
  \end{tabular}}
  \caption{\textbf{Comparison with the base model and prior video-to-audio models} on VidAudio-Bench. Comp.: Qwen3-Omni category compliance. MS: musicality score. CLAP: LAION-CLAP to the scene caption for \sfx and instrument music (in \vtwoa, the model never sees the caption) and to the prompt for BGM. DeSync: audio--video offset predicted by Synchformer, in seconds. IB: ImageBind audio--video score on the category's clips. SFX\%: share of BGM clips in which the judge hears sound effects. Vocal\%: share of clips in which the judge hears speech or singing. AB: Audiobox Aesthetics with the benchmark's category weighting. AudioX (base) and \ours: 20-step ODE sampler, CFG 5; other models: their default sampler and guidance. \textbf{Bold}: best; \underline{underlined}: second best.}
  \label{tab:main}
  \vspace{-1.1em}
\end{table*}

\subsection{Setup}
\label{sec:setup}

\paragraph{Base model.}
We apply the above training pipeline to AudioX~\cite{tian2025audiox}, a 2.2B-parameter latent diffusion transformer that generates 44.1\,kHz stereo audio in the latent space of a VAE (64 channels, $2048\times$ temporal downsampling).
It is conditioned on a text prompt (T5-base), the video (CLIP ViT-B/32 frame features at 5\,fps and Synchformer~\cite{iashin2024synchformer} features) and an optional audio prompt, which we leave empty, and it uses the cosine $v$-prediction schedule of \cref{sec:prelim}.
Null conditioning is implemented by zeroing all conditioning tokens, consistent with the condition dropout used during training. The default sampling configuration uses a 250-step DPM-Solver++ (3M) SDE sampler at $\text{CFG}=7$.
Following \cref{sec:rl-recipe}, we roll out with the 20-step deterministic DPM-Solver++ (3M) at $\text{CFG}=1$, with precomputed Synchformer features for every training clip.

\vspace{-1em}
\paragraph{Training data.}
The \sfx and instrument-music experts are trained on cleaned subsets of VisualSound~\cite{viertola2025visualsound}, which is a subset of VGGSound~\cite{chen2020vggsound} with strong audio--visual correspondence.
Based on VGGSound labels, we keep 217 SFX classes out of the 308 audio classes in VisualSound. Qwen3-Omni (30B-A3B-Instruct)~\cite{xu2025qwen3omni} then listens to the audio clip, and we accept it as a training sample only if the clip contains no speech, singing, or music. Similarly, we select 59 instrument-performance VGGSound labels, mapped to 56 AudioSet classes in BEATs reward's instrumental-music family. The same Qwen3-Omni model excludes clips with speech or singing and keeps clips with clear instrumental sound. 
The \sfx expert training uses the prompt: ``Generate audio for the video with the sound: \{description\}''. The instrument-music expert is trained with the prompt: ``Generate music for the video with the sound: \{description\}''. ``description'' is filled by the VGGSound label in both prompts.
For BGM, we clean FineVideo~\cite{farre2024finevideo}. Speech-free 10\,s windows are located with their transcripts. Qwen3-Omni judges music from both the audio and the video frames, keeping real instrumental background music rather than an on-screen performance or a music visualizer.
The judge also writes a one-sentence description of each window, which forms the training prompt ``Generate background music for the video, matching this description: \{description\}''. 

\vspace{-1em}
\paragraph{Implementation.}
All experts and students are full-parameter fine-tunes of the base model on one node with $1 \times 8$ H100 GPUs, with FP32 master weights, BF16 compute, AdamW (learning rate $10^{-6}$, weight decay $10^{-4}$), cosine decay after 5\% warmup and gradient clipping at 1.
Experts use 48 prompts $\times$ 24 samples per step, $\beta=0.1$, $A_{\max}=5$, no KL term and a 1,000-step schedule.
The student starts from the uniform weight average of the \sfx and instrument-music experts and uses 192 prompts $\times$ 6 samples per step (the same 1,152 samples) and a 500-step schedule.
For \ours, all three experts are active for the first 100 steps (80 \sfx, 80 instrument-music and 32 BGM prompts per step), and the \sfx and instrument-music experts for 200 further steps.
The selected experts cost about 17, 19, and 4.5 node-hours (GPU hours / 8) for \sfx, instrument music, and BGM teacher training, respectively. 100 distillation steps with 3 teachers take about 7 node-hours, and 200 further distillation steps with 2 teachers take about 14 node-hours. 

\vspace{-1em}
\paragraph{Benchmark.}
We evaluate on VidAudio-Bench~\cite{zhang2026vidaudiobench}: 1,634 clips in five categories (\sfx 400, instrument music 191, BGM 231, singing 400, speech 412).
Every clip is generated in the benchmark's two input modes: \vtwoa, where the model gets the video and a generic category prompt (\eg ``Background music matching the video scene.''), and \vttwoa, where it gets the video and the text description.
Beyond VidAudio-Bench, we evaluate video-to-music generation in \vtwoa mode on V2M-bench~\cite{tian2025vidmuse} containing 3,105 10\,s clips from 300 music videos.
As in VidAudio-Bench's \vtwoa mode, every model receives the same generic text prompt.

\vspace{-1em}
\paragraph{Metrics.}
We report the following metrics per audio category: Audiobox Aesthetics~\cite{tjandra2025audiobox} with VidAudio-Bench's category-specific weighting, LAION-CLAP~\cite{wu2023laionclap} similarity to the text prompt (\vtwoa mode also uses the text caption that the model did not see in the prompt), DeSync~\cite{iashin2024synchformer} for \sfx and instrument music, and Musicality Score (MS) for music.
From the MMAudio av-benchmark, we add ImageBind~\cite{girdhar2023imagebind} audio--video score. Other av-benchmark metrics are in the supplementary.
Qwen3-Omni~\cite{xu2025qwen3omni}, given only the generated audio, judges which content type dominates (category compliance) and whether speech, singing, instrumental music, background music or sound effects are present.
\Cref{tab:main} reports the share of clips in which the judge hears speech or singing (Vocal\%) and, for BGM, sound effects (SFX\%).
Models differ in output loudness by several dB. To minimize the impact of loudness level on evaluation metrics, we score every model on per-clip peak-normalized copies of its output.

\vspace{-1em}
\paragraph{Baselines and guidance.}
We compare \ours with ThinkSound~\cite{liu2025thinksound}, PrismAudio~\cite{liu2026prismaudio}, MMAudio~\cite{cheng2025mmaudio} (large, 44.1\,kHz) and HunyuanVideo-Foley~\cite{shan2025hunyuanvideofoley}, each with its released weights, default sampler and guidance scale.
The base model and our models are sampled with the 20-step ODE sampler with $\text{CFG}= 5$ in \cref{tab:main}.

\subsection{Comparisons}
\label{sec:main-results}

\begin{figure*}[!t]
  \centering
  \includegraphics[width=0.9\textwidth]{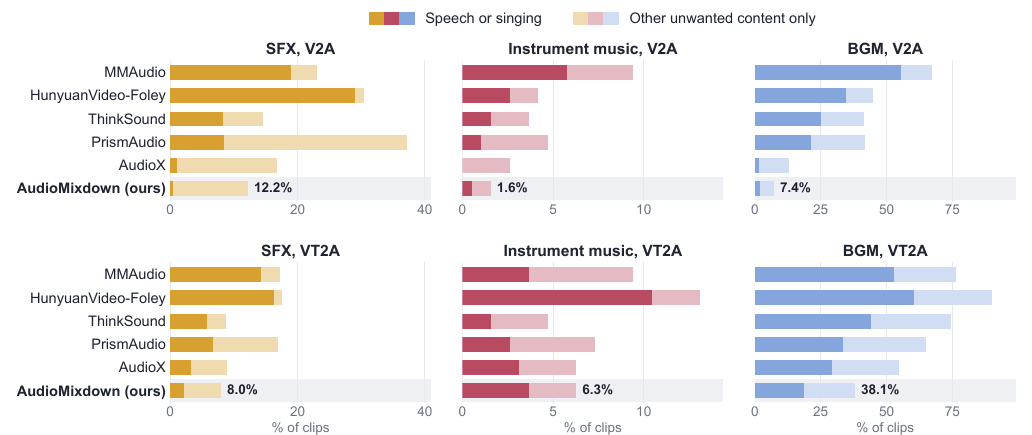}
  \caption{\textbf{Unwanted content} on VidAudio-Bench (\% of clips, lower is better), from the per-clip Qwen3-Omni judgments. Bar length: clips in which the judge hears any content type that should not be there (\sfx: speech, singing, instrumental or background music; instrument music and BGM: speech, singing or sound effects); darker part: clips with speech or singing. Models and settings as in \cref{tab:main}. Each domain has its own axis scale.}
  \vspace{-1.2em}
  \label{fig:unwanted}
\end{figure*}

\paragraph{Against the base model.}
Compared with AudioX, \ours improves on most metrics of \cref{tab:main} in each input mode.
Audiobox Aesthetics improves in all six domain--mode cells, most for \sfx (\vtwoa) and BGM (\vttwoa).
The gains extend to metrics that were never rewards: LAION-CLAP to a scene caption the model did not see (\sfx \vtwoa 0.239$\to$0.285), ImageBind for \sfx and instrument music, BGM category compliance (\vttwoa 0.753$\to$0.931), and the share of BGM clips in which the judge hears sound effects (\vttwoa 33.3$\to$22.1\%) or speech and singing (\vttwoa 29.4$\to$18.6\%).

\vspace{-1em}
\paragraph{Against prior models.}
\ours outperforms PrismAudio, the prior RL-trained video-to-audio model, on most metrics in each mode.
Compared with all four prior models, it has the best Audiobox score in five of six cells, the best BGM musicality, the fewest \sfx and BGM clips with speech or singing, the fewest BGM clips with sound effects, and in \vtwoa the highest caption CLAP in all three domains.
Its synchronization improves compared with AudioX but remains behind all four prior models, indicating a more dedicated synchronization module is probably needed for better synchronization performance of AudioX.

\vspace{-1em}
\paragraph{Unwanted content.}
\Cref{fig:unwanted} shows how often each model generates content that does not belong to the requested domain.
\ours has the fewest such clips in five of the six domain--mode cells.
Relative to AudioX, the reduction is largest for BGM, where the prior models add speech or singing to 21--61\% of clips, against 2.2\% (\vtwoa) and 18.6\% (\vttwoa) for \ours.
No reward penalizes unwanted content.

\subsection{Additional video-to-music evaluations}
\label{sec:v2m-results}

On a video-to-music benchmark, V2M-bench (\cref{tab:v2m}), \ours has the highest musicality and content usefulness and the second-highest production quality. It achieves first- or second-place performance on most metrics. 

\begin{table}[!h]
  \centering
  \setlength{\tabcolsep}{3pt}
  \resizebox{0.95\columnwidth}{!}{%
  \begin{tabular}{@{}lccccc@{}}
    \toprule
    Model & MS $\uparrow$ & PQ$\uparrow$ & CU$\uparrow$ & Rhythm$\uparrow$ & FD$_\text{PaSST}$$\downarrow$ \\
    \midrule
    MMAudio~\cite{cheng2025mmaudio} & 0.634 & 7.33 & 6.95 & 0.206 & 378.1 \\
    HunyuanVideo-Foley~\cite{shan2025hunyuanvideofoley} & 0.579 & \textbf{7.71} & 7.14 & 0.221 & 482.6 \\
    ThinkSound~\cite{liu2025thinksound} & 0.585 & 7.44 & 6.98 & \textbf{0.237} & 389.2 \\
    PrismAudio~\cite{liu2026prismaudio} & 0.631 & 7.06 & 6.71 & 0.215 & 411.4 \\
    AudioX~\cite{tian2025audiox} & \underline{0.649} & 7.29 & \underline{7.30} & \underline{0.226} & \textbf{352.3} \\
    \ours (ours) & \textbf{0.655} & \underline{7.49} & \textbf{7.44} & 0.224 & \underline{367.6} \\
    \bottomrule
  \end{tabular}}
  \caption{\textbf{Video-to-music on V2M-bench} (3,105 10\,s clips). MS: musicality score; PQ, CU: Audiobox production quality and content usefulness; Rhythm: rhythmic synchronization; FD against the original music. Models and samplers as in \cref{tab:main}. \textbf{Bold}: best; \underline{underlined}: second best.}
  \label{tab:v2m}
\end{table}

\subsection{From teachers to student}
\label{sec:results-consolidation}

\begin{table*}[t]
  \centering
  \setlength{\tabcolsep}{2.2pt}
  \resizebox{\textwidth}{!}{%
  \begin{tabular}{@{}l cccccc cccccc cccccc@{}}
    \toprule
     & \multicolumn{6}{c}{\sfx} & \multicolumn{6}{c}{Instrument Music} & \multicolumn{6}{c}{BGM} \\
    \cmidrule(lr){2-7}\cmidrule(lr){8-13}\cmidrule(lr){14-19}
    Model & Comp.$\uparrow$ & CLAP$\uparrow$ & DeSync (s)$\downarrow$ & IB$\uparrow$ & Vocal\%$\downarrow$ & AB$\uparrow$ & Comp.$\uparrow$ & MS $\uparrow$ & CLAP$\uparrow$ & DeSync (s)$\downarrow$ & IB$\uparrow$ & AB$\uparrow$ & Comp.$\uparrow$ & MS $\uparrow$ & CLAP$\uparrow$ & SFX\%$\downarrow$ & Vocal\%$\downarrow$ & AB$\uparrow$ \\
    \midrule
    \rowcolor{gray!15} \multicolumn{19}{@{}l}{\textit{(a) \vtwoa: video and a generic category prompt}} \\
    AudioX~\cite{tian2025audiox} & 0.787 & 0.164 & 1.055 & 0.171 & 1.5 & 4.38 & \underline{0.974} & \underline{0.608} & 0.261 & 1.078 & 0.270 & 6.30 & 0.952 & \underline{0.640} & 0.215 & 5.6 & \underline{0.4} & 6.33 \\
    \sfx expert & \textbf{0.873} & \textbf{0.260} & \textbf{0.979} & 0.211 & \textbf{0.8} & \textbf{5.76} & 0.969 & 0.590 & 0.280 & \textbf{0.987} & \underline{0.312} & \underline{6.56} & 0.909 & 0.636 & 0.211 & 9.5 & 1.3 & 6.34 \\
    Instrument-music expert & 0.823 & 0.238 & 1.022 & \textbf{0.241} & 4.0 & 4.72 & \textbf{1.000} & 0.600 & \underline{0.303} & 1.006 & \textbf{0.346} & 6.44 & 0.948 & 0.602 & 0.214 & 6.5 & 3.0 & 6.19 \\
    BGM expert & 0.507 & 0.154 & 1.066 & 0.165 & \underline{1.2} & 5.56 & \textbf{1.000} & \textbf{0.626} & 0.238 & 1.059 & 0.253 & \textbf{6.86} & \textbf{1.000} & \textbf{0.647} & \textbf{0.265} & \textbf{0.0} & \textbf{0.0} & \textbf{7.48} \\
    \ours (ours) & \underline{0.853} & \underline{0.258} & \underline{0.994} & \underline{0.215} & \textbf{0.8} & \underline{5.74} & \textbf{1.000} & 0.599 & \textbf{0.306} & \underline{0.998} & \textbf{0.346} & 6.47 & \underline{0.970} & 0.620 & \underline{0.228} & \underline{4.3} & 0.9 & \underline{6.72} \\
    \midrule
    \rowcolor{gray!15} \multicolumn{19}{@{}l}{\textit{(b) \vttwoa: video and the scene caption}} \\
    AudioX~\cite{tian2025audiox} & \underline{0.935} & 0.257 & 1.007 & 0.223 & \underline{2.2} & 4.23 & 0.937 & \underline{0.595} & 0.331 & 1.028 & 0.317 & 5.99 & 0.766 & 0.590 & \textbf{0.203} & 35.1 & 18.6 & 5.69 \\
    \sfx expert & \textbf{0.940} & \underline{0.313} & \textbf{0.951} & 0.236 & \textbf{2.0} & \textbf{5.67} & 0.927 & 0.577 & 0.325 & 0.991 & 0.339 & 6.33 & 0.649 & 0.546 & \underline{0.195} & 47.2 & 17.7 & 5.75 \\
    Instrument-music expert & 0.915 & 0.298 & 1.004 & \textbf{0.265} & 5.0 & 4.57 & \textbf{0.984} & 0.586 & \textbf{0.343} & \underline{0.972} & \underline{0.366} & 6.32 & 0.823 & 0.575 & 0.190 & 26.8 & 28.6 & 5.71 \\
    BGM expert & 0.802 & 0.250 & 1.013 & 0.218 & 2.8 & 4.59 & \underline{0.979} & \textbf{0.614} & 0.315 & 1.043 & 0.306 & \textbf{6.53} & \textbf{0.996} & \textbf{0.658} & 0.163 & \textbf{0.4} & \textbf{1.7} & \textbf{7.43} \\
    \ours (ours) & 0.920 & \textbf{0.316} & \underline{0.965} & \underline{0.243} & \underline{2.2} & \underline{5.64} & \underline{0.979} & 0.590 & \underline{0.339} & \textbf{0.965} & \textbf{0.369} & \underline{6.36} & \underline{0.922} & \underline{0.622} & 0.154 & \underline{15.2} & \underline{13.0} & \underline{6.86} \\
    \bottomrule
  \end{tabular}}
  \caption{\textbf{The experts, the base model and \ours} on VidAudio-Bench, all with the 20-step ODE sampler at CFG 1, the setting in which the experts were trained and selected. Columns as in \cref{tab:main}, which reports CFG 5. \sfx and instrument-music experts: step 300; BGM expert: step 100. \textbf{Bold}: best; \underline{underlined}: second best.}
  \vspace{-1em}
  \label{tab:experts}
\end{table*}

\Cref{tab:experts} compares the three experts with the base model and with \ours, all at $\text{CFG}=1$.

\vspace{-1em}
\paragraph{Teachers.}
Each teacher improves its own domain over the base model.
The \sfx expert raises \sfx Audiobox from 4.38 to 5.76 and caption CLAP from 0.164 to 0.260 in \vtwoa. The instrument-music expert raises instrument-music compliance to 1.000. The BGM expert raises BGM compliance in \vttwoa from 0.766 to 0.996 and Audiobox from 5.69 to 7.43, with almost no sound effects or vocals left in its BGM.

\vspace{-1em}
\paragraph{Student.}
\ours matches the \sfx and instrument-music experts in their domains: \sfx Audiobox 5.74 against 5.76 and caption CLAP 0.258 against 0.260, and instrument-music compliance 1.000.
It keeps part of the BGM expert's gains: in \vttwoa, BGM compliance rises from 0.766 for AudioX to 0.922 (0.996 for the expert) and Audiobox from 5.69 to 6.86 (7.43).

\subsection{Ablations}
\Cref{tab:ablation} compares routed on-policy distillation with two other ways of obtaining one unified student model from the \sfx and instrument-music experts, at the same number of training steps: supervised fine-tuning (SFT) of the student on expert samples, and a single, joint RL run on both domains in which each sample is scored by its own domain's expert reward.
OPD ranks best overall (1.53) and in Audiobox, synchronization and category compliance.
SFT on expert samples has the best semantic-alignment rank (1.54 against 1.83) but falls behind in Audiobox and musicality.
Joint RL ranks below both distillation variants overall (2.83) and in every family except musicality.
\begin{table}[!h]
  \centering
  \footnotesize
  \setlength{\tabcolsep}{3pt}
  \begin{tabular}{@{}lcccc@{}}
    \toprule
    Mean rank $\downarrow$ & AudioX & OPD & Off-policy SFT & Joint RL \\
    \midrule
    Audiobox (4) & 3.81 & \textbf{1.06} & 2.44 & 2.69 \\
    Musicality (5) & \textbf{1.55} & 2.45 & 3.65 & 2.35 \\
    Semantic alignment (3) & 3.38 & 1.83 & \textbf{1.54} & 3.25 \\
    Synchronization (1) & 4.00 & \textbf{1.00} & 2.25 & 2.75 \\
    Category compliance (1) & 3.25 & \textbf{1.75} & 2.12 & 2.88 \\
    \midrule
    \textbf{Overall} & 3.38 & \textbf{1.53} & 2.26 & 2.83 \\
    \bottomrule
  \end{tabular}
  \caption{\textbf{Ablations. Combining the \sfx and instrument-music experts via OPD, off-policy SFT, and joint RL}, all at step 200 and CFG 1. OPD: routed on-policy distillation from the two experts; off-policy SFT: the student fine-tuned with the flow-matching loss on a fixed set of expert samples; joint RL: one DiffusionNFT run on both domains from AudioX, each sample scored by its domain's expert reward. Rows: mean rank over \sfx and instrument music (1 = best of the four; ties share the average rank). Each family’s metric ranks are averaged within every input mode (\vtwoa or \vttwoa) $\times$ category (\sfx or instrument music) pair, and then over these pairs. Overall averages all 18 family-by-pair means ($4 \times 5 - 2$ since musicality is only measured for instrument music). Metrics are: Audiobox: PQ, CE, CU and the weighted score; musicality: MS, PCE, GS, EBR and the share of valid transcriptions; semantic alignment: LAION-CLAP to the prompt and to the caption, MS-CLAP; synchronization: DeSync; category compliance: Qwen3-Omni. \textbf{Bold}: best rank.}
  \vspace{-1.7em}
  \label{tab:ablation}
\end{table}

\section{Discussion}
\label{sec:discussion}

\paragraph{Why not one joint RL run?}
Balancing different rewards and handling potential trade-offs are important concerns in RL runs. A joint RL run is constrained to a single universal stopping step, whereas each of our experts is stopped at its own step. Stopping at the BGM expert's step would end the \sfx and instrument-music training far before their selected step, and continuing to theirs would train BGM well past its best step.
Even for \sfx and instrument music, whose experts stop at the same step, a joint RL run trained for the same number of steps ranks below distillation (\cref{tab:ablation}).
Specializing also keeps the method modular in the future. A new domain needs one new expert run and a quota in the distillation batch, while existing experts are reused unchanged.

\vspace{-1em}
\paragraph{Limitations.}
Synchronization improves on the AudioX base model but stays behind other prior models with dedicated synchronization modules, which post-training alone does not reach from this base model. Our explorations and observations indicate that improving synchronization may require additional design for model input and architecture. 

We intentionally leave out the speech and singing categories for improvement. For these audio categories, intelligibility is part of quality: words for speech and lyrics for singing.
The rewards we use (aesthetics, text--audio similarity, and synchronization) do not measure intelligibility. Speech and singing experts would need their domain-specific conditioning (transcripts, lyrics, phoneme timing, and speaker identity) and rewards such as recognizer-based intelligibility and lip synchronization, as studied in video-to-speech and singing-voice synthesis~\cite{prajwal2020lip2wav,yemini2024lipvoicer,liu2022diffsinger}.
We leave such semantically enriched audio generation tasks in omni-audio generative models to future exploration.

Furthermore, we hope to apply such a training recipe to additional audio generative base models to demonstrate its robustness and generalizability. 

\section{Conclusion}
\label{sec:conclusion}

Audio domains disagree about which rewards are applicable, how shared rewards should be read, and how much optimization should be done for each reward. Therefore, we argue that a single joint RL run is a poor fit for a multi-domain video-to-audio generative model.
\ours trains one multi-reward RL expert per audio domain, keeps each at its own step, and distills them into one model by routed on-policy distillation.
Applying it to AudioX yields one model that improves on its base model across sound effects, instrument music and background music, including on metrics never used as rewards, and outperforms the prior RL-trained video-to-audio model on most metrics.

{
    \small
    \bibliographystyle{ieeenat_fullname}
    \bibliography{main}
}

\clearpage
\providecommand{\mainref}[2]{\cref{#1}}
\makeatletter
\setlength{\@fptop}{0pt}\setlength{\@fpsep}{18pt}\setlength{\@fpbot}{0pt plus 1fil}
\setlength{\@dblfptop}{0pt}\setlength{\@dblfpsep}{18pt}\setlength{\@dblfpbot}{0pt plus 1fil}
\makeatother

\maketitlesupplementary

\section{Calculation of rewards}
\label{sec:supp-rewards}
\subsection{BEATs tagger in instrument music reward}

For a clip whose instrument label maps to the AudioSet classes $\mathcal{C}_y$, let $p^{\text{gen}}_c$ and $p^{\text{ref}}_c$ be the tagger's probabilities of class $c$ for the generated audio and the clip's original recording, and let $p_{\text{fam}}=\max_{c\in\mathcal{F}}p_c$ be the family probability over the set $\mathcal{F}$ of 56 instrument classes. The reward is
\begin{equation*}
  \begin{aligned}
    s_{\text{inst}} &= 1-\tfrac{1}{|\mathcal{C}_y|}\textstyle\sum_{c\in\mathcal{C}_y}\mathrm{JS}\big(p^{\text{gen}}_c,\,p^{\text{ref}}_c\big),\\
    s_{\text{fam}} &= 1-\mathrm{JS}\big(p^{\text{gen}}_{\text{fam}},\,p^{\text{ref}}_{\text{fam}}\big),\\
    g &= \min\big(p^{\text{gen}}_{\text{fam}}/p^{\text{ref}}_{\text{fam}},\,1\big),\\
    \text{BEATs} &= g\,\big(0.7\,s_{\text{inst}}+0.3\,s_{\text{fam}}\big),
  \end{aligned}
  \label{eq:r-beats}
\end{equation*}
where $\mathrm{JS}(p,q)=h\big(\tfrac{p+q}{2}\big)-\tfrac12h(p)-\tfrac12h(q)$ is the Jensen--Shannon divergence in bits between Bernoulli distributions with parameters $p$ and $q$, and $h(p)=-p\log_2p-(1-p)\log_2(1-p)$ is the binary entropy, so every term lies in $[0,1]$. The gate $g$ lowers the score when the generated audio is less clearly instrumental music than the original.

\subsection{Musicality score in BGM reward}

Musicality is another BGM reward term, computed following VidAudio-Bench's musicality score (MS).
Basic Pitch~\cite{bittner2022basicpitch} transcribes the $T=10$\,s clip into notes $\{(s_j,e_j,p_j)\}_{j=1}^{N}$ with onset $s_j$ (when a note starts, in seconds), offset $e_j$ (when a note ends, in seconds) and MIDI pitch $p_j$, which we place on a fixed grid of 120\,BPM (beat length $\tau=0.5$\,s). %
The pitch-class entropy (PCE) is the entropy of the notes' pitch-class histogram: with $q_c$ the fraction of the $N$ notes whose pitch class $p_j \bmod 12$ (the note name C, C$\sharp$, \dots, B, regardless of octave) equals $c$, $\text{PCE}=-\sum_{c} q_c\log_2 q_c$, which ranges from 0 (a single pitch class) to $\log_2 12$ (all twelve equally often).
The empty-beat rate (EBR) is the share of the $B=\lceil T/\tau\rceil$ beats in which no note sounds, and the groove similarity (GS) compares the 16-step onset patterns $g_m\in\{0,1\}^{16}$ of the $M=\lfloor T/4\tau\rfloor$ complete bars, where $g_m[k]=1$ if a note starts in step $k$ of bar $m$. GS would be high for music that repeats a rhythmic pattern bar after bar, and low for rhythmically erratic output. The complete MS calculation is as follows:
\begin{align*}
  \text{MS} &= \frac{1}{3}\Big[\text{GS}+\Big(1-\frac{\text{PCE}}{\log_2 12}\Big)+(1-\text{EBR})\Big].
\end{align*}
Each term lies in $[0,1]$, and a clip without any transcribed note gets $\text{MS}=0$.

\subsection{Rhythmic synchronization in BGM reward}
Another BGM-specific reward is the rhythmic synchronization score.
The video is sampled at 10\,fps as $128\times128$ grayscale frames $I_t$ with values in $[0,1]$. The motion envelope $m_t$ is the mean absolute difference between consecutive frames. The audio energy envelope $a_t$ is the root mean square of the mono waveform $y$ in consecutive 100\,ms bins, so both envelopes have 100 values at the same rate:
\begin{align*}
  m_t = \frac{1}{|\Omega|} & \sum_{x\in\Omega}\big|I_{t+1}(x)-I_t(x)\big|, \quad
  a_t = \Big(\frac{1}{|\mathcal{B}_t|}\sum_{i\in\mathcal{B}_t} y_i^2\Big)^{1/2},\\
  r_\ell &= \operatorname{corr}\big(m_t,\,a_{t+\ell}\big), \qquad \ell\in\{-20,\dots,20\},\\
  \text{Rhythm} &= \frac{1+r_{\ell^*}}{2}\cdot 2^{-|\ell^*|\,\delta/h}, \qquad \ell^*=\arg\max_{\ell}\, r_\ell,
\end{align*}
where $\Omega$ is the set of pixels, $\mathcal{B}_t$ the samples in bin $t$, $\operatorname{corr}$ the Pearson correlation over the overlapping part of the two envelopes, $\delta=0.1$\,s the bin length and $h=0.5$\,s a half-life: the best correlation within $\pm2$\,s of lag is mapped to $[0,1]$ and halved for every 0.5\,s of lag.
An envelope without any variation scores 0.

\section{Full results}
\label{sec:supp-full}
\Cref{tab:full-v2a-sfx,tab:full-v2a-instrument,tab:full-v2a-bgm,tab:full-v2a-singing,tab:full-v2a-speech,tab:full-v2a-all,tab:full-vt2a-sfx,tab:full-vt2a-instrument,tab:full-vt2a-bgm,tab:full-vt2a-singing,tab:full-vt2a-speech,tab:full-vt2a-all} report every metric we computed, per input mode and category, including speech and singing, and pooled over all categories, for the six models compared in \mainref{tab:main}{Tab.~2} of the main paper.
Beyond \mainref{tab:main}{Tab.~2} of the main paper, they give MS-CLAP for \sfx, CLAP to the category prompt in \vtwoa, ImageBind for BGM, KL and FD on PaSST per category, and each unwanted content type separately; FD on PaSST, PANNs and VGGish, KL on PaSST and PANNs, and IS on PaSST and PANNs, pooled over all categories, are in \cref{tab:full-v2a-all,tab:full-vt2a-all}. \Cref{tab:unwanted} lists the values plotted in \mainref{fig:unwanted}{Fig.~2} of the main paper: the share of clips with speech or singing and the share with any content type that should not be there.

\paragraph{Speech and singing.}
We train no expert for these categories, so their results show how distillation affects categories without one.
Singing improves markedly in \vtwoa: category compliance rises from 0.552 for AudioX to 0.973, the share of clips without singing falls from 23.0\% to 0.7\%, and FD on PaSST falls from 756 to 290.
In \vttwoa, singing compliance rises less (0.670 to 0.713).
Results for speech are mixed (\cref{tab:full-v2a-speech,tab:full-vt2a-speech}).

\begin{table*}[t]
  \centering
  \footnotesize
  \setlength{\tabcolsep}{4pt}
  \begin{tabular}{@{}lrrrrrr@{}}
    \toprule
    Metric & MMAudio & HY-Foley & ThinkSound & PrismAudio & AudioX & \ours \\
    \midrule
    Audiobox (weighted) $\uparrow$ & 4.667 & \underline{4.783} & 4.542 & 4.733 & 4.674 & \textbf{5.527} \\
    LAION-CLAP to category prompt $\uparrow$ & 0.082 & 0.066 & 0.089 & 0.033 & \underline{0.130} & \textbf{0.144} \\
    LAION-CLAP to caption (not seen) $\uparrow$ & \underline{0.282} & 0.193 & 0.218 & 0.121 & 0.239 & \textbf{0.285} \\
    MS-CLAP (caption) $\uparrow$ & 0.368 & \textbf{0.396} & 0.371 & 0.340 & 0.352 & \underline{0.391} \\
    DeSync (s) $\downarrow$ & \textbf{0.468} & 0.527 & 0.586 & \underline{0.524} & 1.003 & 0.880 \\
    Qwen3-Omni compliance $\uparrow$ & 0.858 & 0.868 & \textbf{0.917} & 0.655 & 0.838 & \underline{0.880} \\
    KL PaSST $\downarrow$ & \textbf{1.827} & 2.562 & \underline{2.433} & 3.340 & 2.569 & 2.438 \\
    FD PaSST$^\dagger$ $\downarrow$ & \textbf{478} & 529 & 526 & 663 & 556 & \underline{515} \\
    ImageBind score $\uparrow$ & \textbf{0.312} & \underline{0.298} & 0.207 & 0.155 & 0.232 & 0.255 \\
    Unwanted: speech (\%) $\downarrow$ & 17.5 & 29.0 & 7.2 & 6.2 & \underline{0.8} & \textbf{0.0} \\
    Unwanted: singing (\%) $\downarrow$ & 1.8 & \textbf{0.2} & 1.2 & 3.0 & \textbf{0.2} & \underline{0.5} \\
    Unwanted: instrumental music (\%) $\downarrow$ & \underline{5.2} & \textbf{2.2} & 7.2 & 31.5 & 16.0 & 11.8 \\
    Unwanted: background music (\%) $\downarrow$ & 3.0 & \textbf{1.2} & 3.8 & 15.5 & 3.2 & \underline{1.8} \\
    \bottomrule
  \end{tabular}
  \caption{\textbf{Full results, \vtwoa, \sfx.} HY-Foley: HunyuanVideo-Foley. AudioX: the base model. \ours: our model. AudioX and \ours at CFG 5 with the 20-step ODE sampler, other models at their default sampler and guidance. \textbf{Bold}: best in the row; \underline{underlined}: second best. $^\dagger$FD on one category (191--412 clips) is indicative only. Unwanted: share of clips in which the Qwen3-Omni judge hears content that should not be there, or misses the requested vocal. LAION-CLAP to category prompt: to the generic \vtwoa prompt the model received, ``Realistic foley sound synchronized with the video.'' (the same for every clip). LAION-CLAP to caption (not seen): to VidAudio-Bench's per-clip annotation, the \vttwoa prompt, which the model does not see in \vtwoa; this is the CLAP in \mainref{tab:main}{Tab.~2} of the main paper. MS-CLAP (caption): to the same per-clip annotation.}
  \label{tab:full-v2a-sfx}
\end{table*}

\begin{table*}[t]
  \centering
  \footnotesize
  \setlength{\tabcolsep}{4pt}
  \begin{tabular}{@{}lrrrrrr@{}}
    \toprule
    Metric & MMAudio & HY-Foley & ThinkSound & PrismAudio & AudioX & \ours \\
    \midrule
    Audiobox (weighted) $\uparrow$ & 6.119 & 6.284 & 6.082 & 6.161 & \underline{6.512} & \textbf{6.582} \\
    LAION-CLAP to category prompt $\uparrow$ & 0.203 & 0.175 & 0.234 & \underline{0.238} & 0.234 & \textbf{0.241} \\
    LAION-CLAP to caption (not seen) $\uparrow$ & 0.294 & 0.236 & 0.284 & 0.235 & \underline{0.295} & \textbf{0.309} \\
    DeSync (s) $\downarrow$ & \textbf{0.280} & 0.349 & 0.291 & \underline{0.281} & 0.988 & 0.848 \\
    Musicality $\uparrow$ & 0.608 & 0.590 & 0.593 & \textbf{0.616} & 0.606 & \underline{0.611} \\
    Qwen3-Omni compliance $\uparrow$ & 0.963 & \textbf{1.000} & 0.984 & 0.969 & 0.974 & \underline{0.990} \\
    KL PaSST $\downarrow$ & \textbf{0.804} & 1.266 & 0.911 & 1.749 & 1.131 & \underline{0.906} \\
    FD PaSST$^\dagger$ $\downarrow$ & \underline{469} & 541 & 504 & 596 & 490 & \textbf{401} \\
    ImageBind score $\uparrow$ & \textbf{0.394} & \underline{0.369} & 0.334 & 0.267 & 0.348 & 0.357 \\
    Unwanted: speech (\%) $\downarrow$ & 3.1 & 1.6 & \underline{0.5} & \underline{0.5} & \textbf{0.0} & \textbf{0.0} \\
    Unwanted: singing (\%) $\downarrow$ & 3.1 & 1.0 & 1.0 & \underline{0.5} & \textbf{0.0} & \underline{0.5} \\
    Unwanted: sound effects (\%) $\downarrow$ & 3.7 & \underline{1.6} & 2.6 & 4.2 & 2.6 & \textbf{1.0} \\
    \bottomrule
  \end{tabular}
  \caption{\textbf{Full results, \vtwoa, Instrument Music.} Columns and conventions as in \cref{tab:full-v2a-sfx}. LAION-CLAP to category prompt: to the generic \vtwoa prompt the model received, ``Musical instrument performance synchronized with the video.'' (the same for every clip). LAION-CLAP to caption (not seen): to VidAudio-Bench's per-clip annotation, the \vttwoa prompt, which the model does not see in \vtwoa; this is the CLAP in \mainref{tab:main}{Tab.~2} of the main paper.}
  \label{tab:full-v2a-instrument}
\end{table*}

\begin{table*}[t]
  \centering
  \footnotesize
  \setlength{\tabcolsep}{4pt}
  \begin{tabular}{@{}lrrrrrr@{}}
    \toprule
    Metric & MMAudio & HY-Foley & ThinkSound & PrismAudio & AudioX & \ours \\
    \midrule
    Audiobox (weighted) $\uparrow$ & 5.859 & \textbf{7.094} & 6.129 & 5.893 & 6.051 & \underline{6.568} \\
    LAION-CLAP to category prompt $\uparrow$ & 0.119 & 0.166 & \underline{0.220} & 0.197 & 0.203 & \textbf{0.231} \\
    Musicality $\uparrow$ & 0.594 & 0.581 & 0.593 & 0.625 & \textbf{0.633} & \underline{0.627} \\
    Qwen3-Omni compliance $\uparrow$ & 0.680 & \textbf{0.991} & 0.918 & \underline{0.970} & 0.900 & 0.957 \\
    KL PaSST $\downarrow$ & 1.619 & \textbf{1.113} & 1.339 & \underline{1.332} & 1.628 & 1.603 \\
    FD PaSST$^\dagger$ $\downarrow$ & \textbf{714} & 933 & \underline{860} & 872 & 976 & 861 \\
    ImageBind score $\uparrow$ & \textbf{0.202} & \underline{0.189} & 0.128 & 0.133 & 0.134 & 0.151 \\
    Unwanted: speech (\%) $\downarrow$ & 25.1 & 10.8 & 10.4 & 14.7 & \underline{1.3} & \textbf{0.0} \\
    Unwanted: singing (\%) $\downarrow$ & 34.2 & 27.3 & 16.5 & 9.1 & \textbf{0.4} & \underline{2.2} \\
    Unwanted: sound effects (\%) $\downarrow$ & 22.5 & 14.7 & 22.5 & 25.1 & \underline{12.6} & \textbf{5.2} \\
    \bottomrule
  \end{tabular}
  \caption{\textbf{Full results, \vtwoa, BGM.} Columns and conventions as in \cref{tab:full-v2a-sfx}. LAION-CLAP to category prompt: to the generic \vtwoa prompt the model received, ``Background music matching the video scene.'' (the same for every clip). This is the CLAP for BGM in \mainref{tab:main}{Tab.~2} of the main paper.}
  \label{tab:full-v2a-bgm}
\end{table*}

\begin{table*}[t]
  \centering
  \footnotesize
  \setlength{\tabcolsep}{4pt}
  \begin{tabular}{@{}lrrrrrr@{}}
    \toprule
    Metric & MMAudio & HY-Foley & ThinkSound & PrismAudio & AudioX & \ours \\
    \midrule
    LAION-CLAP to category prompt $\uparrow$ & 0.301 & 0.227 & \underline{0.323} & 0.293 & 0.278 & \textbf{0.362} \\
    Musicality $\uparrow$ & \underline{0.610} & 0.567 & 0.579 & 0.588 & 0.609 & \textbf{0.618} \\
    Qwen3-Omni compliance $\uparrow$ & \underline{0.990} & 0.935 & \textbf{1.000} & 0.927 & 0.552 & 0.973 \\
    KL PaSST $\downarrow$ & \textbf{0.866} & 1.862 & \underline{0.880} & 1.717 & 2.472 & 0.904 \\
    FD PaSST$^\dagger$ $\downarrow$ & \underline{326} & 646 & 351 & 591 & 756 & \textbf{290} \\
    ImageBind score $\uparrow$ & \textbf{0.337} & \underline{0.307} & 0.285 & 0.273 & 0.200 & 0.268 \\
    Unwanted: no singing (\%) $\downarrow$ & \underline{0.7} & 2.5 & \textbf{0.0} & \textbf{0.0} & 23.0 & \underline{0.7} \\
    Unwanted: speech (\%) $\downarrow$ & 3.2 & 3.2 & \underline{0.8} & \textbf{0.5} & 1.2 & \underline{0.8} \\
    \bottomrule
  \end{tabular}
  \caption{\textbf{Full results, \vtwoa, Singing.} Columns and conventions as in \cref{tab:full-v2a-sfx}.}
  \label{tab:full-v2a-singing}
\end{table*}

\begin{table*}[t]
  \centering
  \footnotesize
  \setlength{\tabcolsep}{4pt}
  \begin{tabular}{@{}lrrrrrr@{}}
    \toprule
    Metric & MMAudio & HY-Foley & ThinkSound & PrismAudio & AudioX & \ours \\
    \midrule
    LAION-CLAP to category prompt $\uparrow$ & 0.183 & 0.178 & \underline{0.302} & \textbf{0.357} & 0.281 & \underline{0.302} \\
    Qwen3-Omni compliance $\uparrow$ & \textbf{0.973} & \underline{0.971} & 0.782 & 0.937 & 0.774 & 0.716 \\
    KL PaSST $\downarrow$ & \textbf{0.513} & 0.708 & 0.743 & \underline{0.658} & 1.036 & 1.004 \\
    FD PaSST$^\dagger$ $\downarrow$ & \textbf{227} & 300 & \underline{290} & 292 & 330 & 313 \\
    ImageBind score $\uparrow$ & \underline{0.331} & \textbf{0.339} & 0.297 & 0.305 & 0.250 & 0.281 \\
    Unwanted: no speech (\%) $\downarrow$ & \underline{2.2} & \textbf{1.7} & 20.6 & 6.1 & 16.7 & 22.1 \\
    Unwanted: singing (\%) $\downarrow$ & \underline{2.9} & \textbf{1.9} & 21.4 & 6.3 & 13.1 & 22.6 \\
    Unwanted: background music (\%) $\downarrow$ & \textbf{0.0} & 1.9 & \underline{0.2} & \textbf{0.0} & 1.0 & 0.5 \\
    Unwanted: sound effects (\%) $\downarrow$ & \underline{0.2} & \textbf{0.0} & 1.0 & 0.5 & 8.7 & 5.1 \\
    \bottomrule
  \end{tabular}
  \caption{\textbf{Full results, \vtwoa, Speech.} Columns and conventions as in \cref{tab:full-v2a-sfx}.}
  \label{tab:full-v2a-speech}
\end{table*}

\begin{table*}[t]
  \centering
  \footnotesize
  \setlength{\tabcolsep}{4pt}
  \begin{tabular}{@{}lrrrrrr@{}}
    \toprule
    Metric & MMAudio & HY-Foley & ThinkSound & PrismAudio & AudioX & \ours \\
    \midrule
    Qwen3-Omni compliance, mean of 5 $\uparrow$ & 0.893 & \textbf{0.953} & \underline{0.920} & 0.892 & 0.808 & 0.903 \\
    FD PaSST $\downarrow$ & \textbf{252.1} & 378.5 & 296.5 & 360.3 & 381.2 & \underline{260.4} \\
    FD PANNs $\downarrow$ & \textbf{14.19} & 27.21 & 19.15 & 32.18 & 24.99 & \underline{18.28} \\
    FD VGGish $\downarrow$ & \textbf{2.288} & \underline{2.515} & 2.585 & 4.484 & 3.375 & 3.160 \\
    KL PaSST $\downarrow$ & \textbf{1.012} & 1.428 & \underline{1.136} & 1.581 & 1.758 & 1.260 \\
    KL PANNs $\downarrow$ & \textbf{1.043} & 1.665 & \underline{1.122} & 1.600 & 1.865 & 1.320 \\
    IS PaSST $\uparrow$ & \underline{5.07} & 4.29 & 4.65 & 3.58 & \underline{5.07} & \textbf{6.67} \\
    IS PANNs $\uparrow$ & 6.71 & 5.09 & 5.59 & 3.64 & \underline{6.95} & \textbf{8.17} \\
    ImageBind score $\uparrow$ & \textbf{0.317} & \underline{0.303} & 0.252 & 0.232 & 0.228 & 0.262 \\
    \bottomrule
  \end{tabular}
  \caption{\textbf{Full results, \vtwoa, all categories (pooled).} Columns and conventions as in \cref{tab:full-v2a-sfx}. FD and KL over the 1,434 clips with an original soundtrack, IS over all 1,634 clips; compliance averaged over the five categories.}
  \label{tab:full-v2a-all}
\end{table*}

\begin{table*}[t]
  \centering
  \footnotesize
  \setlength{\tabcolsep}{4pt}
  \begin{tabular}{@{}lrrrrrr@{}}
    \toprule
    Metric & MMAudio & HY-Foley & ThinkSound & PrismAudio & AudioX & \ours \\
    \midrule
    Audiobox (weighted) $\uparrow$ & 4.752 & \underline{4.895} & 4.653 & 4.773 & 4.645 & \textbf{5.434} \\
    LAION-CLAP to caption $\uparrow$ & \textbf{0.391} & 0.328 & 0.308 & 0.278 & 0.329 & \underline{0.353} \\
    MS-CLAP (caption) $\uparrow$ & 0.438 & \textbf{0.473} & 0.422 & 0.413 & 0.410 & \underline{0.439} \\
    DeSync (s) $\downarrow$ & \textbf{0.439} & \underline{0.527} & 0.566 & 0.572 & 0.913 & 0.837 \\
    Qwen3-Omni compliance $\uparrow$ & 0.905 & \underline{0.932} & \textbf{0.943} & 0.868 & 0.927 & \underline{0.932} \\
    KL PaSST $\downarrow$ & \textbf{1.508} & 1.933 & 1.982 & 2.084 & \underline{1.797} & 1.883 \\
    FD PaSST$^\dagger$ $\downarrow$ & \textbf{437} & \underline{463} & 481 & 530 & 474 & 468 \\
    ImageBind score $\uparrow$ & \textbf{0.337} & \underline{0.331} & 0.243 & 0.229 & 0.285 & 0.292 \\
    Unwanted: speech (\%) $\downarrow$ & 14.2 & 16.0 & 5.0 & 6.8 & \underline{3.0} & \textbf{1.8} \\
    Unwanted: singing (\%) $\downarrow$ & \textbf{0.0} & 0.5 & 0.8 & \textbf{0.0} & \underline{0.2} & 0.5 \\
    Unwanted: instrumental music (\%) $\downarrow$ & \underline{3.5} & \textbf{2.0} & 3.8 & 10.8 & 5.8 & 5.8 \\
    Unwanted: background music (\%) $\downarrow$ & 1.2 & \textbf{0.8} & 2.0 & 5.5 & \underline{1.0} & \textbf{0.8} \\
    \bottomrule
  \end{tabular}
  \caption{\textbf{Full results, \vttwoa, \sfx.} Columns and conventions as in \cref{tab:full-v2a-sfx}.}
  \label{tab:full-vt2a-sfx}
\end{table*}

\begin{table*}[t]
  \centering
  \footnotesize
  \setlength{\tabcolsep}{4pt}
  \begin{tabular}{@{}lrrrrrr@{}}
    \toprule
    Metric & MMAudio & HY-Foley & ThinkSound & PrismAudio & AudioX & \ours \\
    \midrule
    Audiobox (weighted) $\uparrow$ & 6.015 & 6.041 & 6.268 & \underline{6.307} & 6.267 & \textbf{6.455} \\
    LAION-CLAP to caption $\uparrow$ & 0.337 & 0.276 & 0.335 & \textbf{0.340} & \underline{0.339} & 0.336 \\
    DeSync (s) $\downarrow$ & \textbf{0.269} & 0.341 & 0.316 & \underline{0.278} & 0.878 & 0.776 \\
    Musicality $\uparrow$ & 0.563 & 0.547 & 0.591 & 0.593 & \underline{0.606} & \textbf{0.610} \\
    Qwen3-Omni compliance $\uparrow$ & 0.948 & 0.937 & \textbf{0.974} & 0.953 & 0.963 & \underline{0.969} \\
    KL PaSST $\downarrow$ & \textbf{0.623} & 1.145 & 0.735 & \underline{0.712} & 0.878 & 0.909 \\
    FD PaSST$^\dagger$ $\downarrow$ & 443 & 485 & 432 & \underline{407} & 433 & \textbf{381} \\
    ImageBind score $\uparrow$ & \textbf{0.407} & \underline{0.384} & 0.370 & 0.365 & 0.377 & \underline{0.384} \\
    Unwanted: speech (\%) $\downarrow$ & 1.6 & 6.8 & \underline{1.0} & \underline{1.0} & \textbf{0.5} & 1.6 \\
    Unwanted: singing (\%) $\downarrow$ & 2.1 & 3.7 & \textbf{0.5} & \underline{1.6} & 2.6 & 2.1 \\
    Unwanted: sound effects (\%) $\downarrow$ & 5.8 & 5.8 & 3.7 & 4.7 & \underline{3.1} & \textbf{2.6} \\
    \bottomrule
  \end{tabular}
  \caption{\textbf{Full results, \vttwoa, Instrument Music.} Columns and conventions as in \cref{tab:full-v2a-sfx}.}
  \label{tab:full-vt2a-instrument}
\end{table*}

\begin{table*}[t]
  \centering
  \footnotesize
  \setlength{\tabcolsep}{4pt}
  \begin{tabular}{@{}lrrrrrr@{}}
    \toprule
    Metric & MMAudio & HY-Foley & ThinkSound & PrismAudio & AudioX & \ours \\
    \midrule
    Audiobox (weighted) $\uparrow$ & 5.485 & 5.445 & 5.372 & 5.152 & \underline{5.757} & \textbf{6.818} \\
    LAION-CLAP to caption $\uparrow$ & 0.192 & \textbf{0.232} & \underline{0.225} & 0.212 & 0.210 & 0.179 \\
    Musicality $\uparrow$ & 0.589 & 0.549 & 0.566 & \underline{0.606} & 0.592 & \textbf{0.622} \\
    Qwen3-Omni compliance $\uparrow$ & 0.628 & 0.554 & 0.667 & 0.701 & \underline{0.753} & \textbf{0.931} \\
    KL PaSST $\downarrow$ & 1.857 & 2.070 & 1.788 & \underline{1.614} & 1.857 & \textbf{1.483} \\
    FD PaSST$^\dagger$ $\downarrow$ & \textbf{742} & 785 & 793 & 839 & 781 & \underline{751} \\
    ImageBind score $\uparrow$ & \underline{0.223} & \textbf{0.282} & 0.175 & 0.167 & 0.190 & 0.198 \\
    Unwanted: speech (\%) $\downarrow$ & 36.4 & 51.1 & 30.7 & 22.9 & \underline{21.6} & \textbf{8.7} \\
    Unwanted: singing (\%) $\downarrow$ & 21.6 & 20.3 & 20.8 & \textbf{12.1} & \underline{12.6} & 13.4 \\
    Unwanted: sound effects (\%) $\downarrow$ & 34.2 & 50.6 & 42.9 & 39.0 & \underline{33.3} & \textbf{22.1} \\
    \bottomrule
  \end{tabular}
  \caption{\textbf{Full results, \vttwoa, BGM.} Columns and conventions as in \cref{tab:full-v2a-sfx}.}
  \label{tab:full-vt2a-bgm}
\end{table*}

\begin{table*}[t]
  \centering
  \footnotesize
  \setlength{\tabcolsep}{4pt}
  \begin{tabular}{@{}lrrrrrr@{}}
    \toprule
    Metric & MMAudio & HY-Foley & ThinkSound & PrismAudio & AudioX & \ours \\
    \midrule
    LAION-CLAP to caption $\uparrow$ & \textbf{0.325} & 0.291 & 0.286 & 0.278 & 0.295 & \underline{0.308} \\
    Musicality $\uparrow$ & \underline{0.587} & 0.563 & 0.585 & \textbf{0.597} & 0.581 & 0.569 \\
    Qwen3-Omni compliance $\uparrow$ & \underline{0.963} & 0.728 & \textbf{0.985} & 0.922 & 0.670 & 0.713 \\
    KL PaSST $\downarrow$ & \underline{1.120} & 1.941 & \textbf{1.076} & 1.396 & 2.286 & 2.115 \\
    FD PaSST$^\dagger$ $\downarrow$ & \textbf{339} & 444 & \underline{385} & 527 & 458 & 399 \\
    ImageBind score $\uparrow$ & \textbf{0.349} & \underline{0.334} & 0.293 & 0.293 & 0.290 & 0.281 \\
    Unwanted: no singing (\%) $\downarrow$ & 3.7 & 26.7 & \textbf{0.2} & \underline{1.7} & 30.8 & 25.0 \\
    Unwanted: speech (\%) $\downarrow$ & 6.8 & 30.5 & \textbf{0.8} & \underline{2.2} & 39.2 & 32.5 \\
    \bottomrule
  \end{tabular}
  \caption{\textbf{Full results, \vttwoa, Singing.} Columns and conventions as in \cref{tab:full-v2a-sfx}.}
  \label{tab:full-vt2a-singing}
\end{table*}

\begin{table*}[t]
  \centering
  \footnotesize
  \setlength{\tabcolsep}{4pt}
  \begin{tabular}{@{}lrrrrrr@{}}
    \toprule
    Metric & MMAudio & HY-Foley & ThinkSound & PrismAudio & AudioX & \ours \\
    \midrule
    LAION-CLAP to caption $\uparrow$ & 0.246 & 0.205 & \textbf{0.262} & 0.252 & 0.255 & \underline{0.259} \\
    Qwen3-Omni compliance $\uparrow$ & \underline{0.985} & \textbf{0.990} & 0.796 & 0.886 & 0.835 & 0.837 \\
    KL PaSST $\downarrow$ & \textbf{0.549} & 0.687 & 0.751 & 0.673 & 0.833 & \underline{0.665} \\
    FD PaSST$^\dagger$ $\downarrow$ & \underline{238} & 249 & 285 & 300 & 280 & \textbf{228} \\
    ImageBind score $\uparrow$ & \underline{0.336} & \textbf{0.347} & 0.307 & 0.309 & 0.269 & 0.306 \\
    Unwanted: no speech (\%) $\downarrow$ & \underline{1.2} & \textbf{0.7} & 19.2 & 11.2 & 10.7 & 14.3 \\
    Unwanted: singing (\%) $\downarrow$ & \underline{1.7} & \textbf{1.0} & 19.9 & 11.2 & 11.9 & 15.0 \\
    Unwanted: background music (\%) $\downarrow$ & \textbf{0.0} & \underline{0.2} & 0.5 & \textbf{0.0} & 1.7 & 1.0 \\
    Unwanted: sound effects (\%) $\downarrow$ & \underline{0.2} & \textbf{0.0} & 0.7 & 0.5 & 3.4 & 1.0 \\
    \bottomrule
  \end{tabular}
  \caption{\textbf{Full results, \vttwoa, Speech.} Columns and conventions as in \cref{tab:full-v2a-sfx}.}
  \label{tab:full-vt2a-speech}
\end{table*}

\twocolumn[{%

  \centering
  \footnotesize
  \setlength{\tabcolsep}{4pt}
  \begin{tabular}{@{}lrrrrrr@{}}
    \toprule
    Metric & MMAudio & HY-Foley & ThinkSound & PrismAudio & AudioX & \ours \\
    \midrule
    Qwen3-Omni compliance, mean of 5 $\uparrow$ & \textbf{0.886} & 0.828 & 0.873 & 0.866 & 0.830 & \underline{0.876} \\
    FD PaSST $\downarrow$ & \underline{251.0} & 272.0 & 270.4 & 308.4 & 269.2 & \textbf{241.1} \\
    FD PANNs $\downarrow$ & \textbf{14.05} & 23.61 & 17.99 & 24.66 & 17.97 & \underline{17.41} \\
    FD VGGish $\downarrow$ & 2.629 & 3.311 & \textbf{1.976} & 2.750 & \underline{2.056} & 2.071 \\
    KL PaSST $\downarrow$ & \textbf{1.062} & 1.494 & \underline{1.178} & 1.228 & 1.544 & 1.403 \\
    KL PANNs $\downarrow$ & \textbf{1.076} & 1.628 & \underline{1.159} & 1.280 & 1.787 & 1.613 \\
    IS PaSST $\uparrow$ & 5.69 & 5.33 & 5.29 & 5.01 & \underline{5.88} & \textbf{6.81} \\
    IS PANNs $\uparrow$ & 7.58 & 6.34 & 6.26 & 5.63 & \underline{7.69} & \textbf{8.24} \\
    ImageBind score $\uparrow$ & \underline{0.332} & \textbf{0.335} & 0.277 & 0.272 & 0.279 & 0.290 \\
    \bottomrule
  \end{tabular}
  \captionof{table}{\textbf{Full results, \vttwoa, all categories (pooled).} Columns and conventions as in \cref{tab:full-v2a-sfx}. FD and KL over the 1,434 clips with an original soundtrack, IS over all 1,634 clips; compliance averaged over the five categories.}
  \label{tab:full-vt2a-all}
  \vspace{18pt}

  \centering
  \footnotesize
  \setlength{\tabcolsep}{4pt}
  \begin{tabular}{@{}lrrrrrrrrrrrr@{}}
    \toprule
    & \multicolumn{4}{c}{\sfx} & \multicolumn{4}{c}{Instrument Music} & \multicolumn{4}{c}{BGM} \\
    \cmidrule(lr){2-5}\cmidrule(lr){6-9}\cmidrule(lr){10-13}
    & \multicolumn{2}{c}{\vtwoa} & \multicolumn{2}{c}{\vttwoa} & \multicolumn{2}{c}{\vtwoa} & \multicolumn{2}{c}{\vttwoa} & \multicolumn{2}{c}{\vtwoa} & \multicolumn{2}{c}{\vttwoa} \\
    Model & vocal & any & vocal & any & vocal & any & vocal & any & vocal & any & vocal & any \\
    \midrule
    MMAudio & 19.0 & 23.0 & 14.2 & 17.2 & 5.8 & 9.4 & 3.7 & 9.4 & 55.4 & 67.1 & 52.8 & 76.2 \\
    HY-Foley & 29.0 & 30.5 & 16.2 & 17.5 & 2.6 & 4.2 & 10.5 & 13.1 & 34.6 & 45.0 & 60.6 & 90.0 \\
    ThinkSound & 8.2 & \underline{14.5} & 5.8 & \underline{8.8} & 1.6 & 3.7 & \textbf{1.6} & \textbf{4.7} & 25.1 & 41.6 & 44.2 & 74.5 \\
    PrismAudio & 8.5 & 37.2 & 6.8 & 17.0 & 1.0 & 4.7 & \underline{2.6} & 7.3 & 21.2 & 42.0 & 33.3 & 64.9 \\
    AudioX & \underline{1.0} & 16.8 & \underline{3.2} & 9.0 & \textbf{0.0} & \underline{2.6} & 3.1 & \underline{6.3} & \textbf{1.7} & \underline{13.0} & \underline{29.4} & \underline{54.5} \\
    \ours & \textbf{0.5} & \textbf{12.2} & \textbf{2.2} & \textbf{8.0} & \underline{0.5} & \textbf{1.6} & 3.7 & \underline{6.3} & \underline{2.2} & \textbf{7.4} & \textbf{18.6} & \textbf{38.1} \\
    \bottomrule
  \end{tabular}
  \captionof{table}{\textbf{Unwanted content} (\% of clips, lower is better), from the per-clip Qwen3-Omni judgments. vocal: the judge hears speech or singing; any: the judge hears any content type that should not be there (\sfx: speech, singing, instrumental or background music; instrument music and BGM: speech, singing, sound effects). Models as in \cref{tab:full-v2a-sfx}. \textbf{Bold}: best and \underline{underlined}: second best in the column.}
  \label{tab:unwanted}
  \vspace{1.5em}
}]

\section{Evaluation protocol}
\label{sec:supp-eval}

\paragraph{VidAudio-Bench inputs.}
We use the released VidAudio-Bench data at a fixed revision: 1,634 clips (\sfx 400, instrument music 191, BGM 231, singing 400, speech 412), each with a silent video, the original video, a generic category prompt for \vtwoa and a scene caption for \vttwoa.
Every model receives the silent video over a fixed 10\,s window decoded from time 0.

\paragraph{Metrics.}
We follow the benchmark's specified metric definitions and fix our own choices where the parameters are not specified. These choices are listed below.
\begin{itemize}
  \item \emph{Audiobox Aesthetics}~\cite{tjandra2025audiobox}: the released checkpoint on the mono 10\,s clip at 16\,kHz. We report the raw CE, CU, PQ and PC axes and the benchmark's category weighting, $0.4\,\text{CE}+0.3\,\text{PQ}+0.3\,\text{CU}$ for \sfx and instrument music and $0.4\,\text{CE}+0.2\,\text{PQ}+0.2\,\text{CU}+0.2\,\text{PC}$ for BGM.
  \item \emph{LAION-CLAP}~\cite{wu2023laionclap}: the cosine similarity between the audio embedding (mono, 48\,kHz) and the text embedding of the model's prompt. In \vtwoa, for \sfx and instrument music, we also use the text embedding of the scene caption the model did not see (please refer to the captions in full results tables). %
  \item \emph{MS-CLAP}~\cite{elizalde2024msclap} (2023 release): the cosine similarity to the scene caption, for \sfx only (please refer to the captions in full results tables).
  \item \emph{DeSync}: the Synchformer~\cite{iashin2024synchformer} checkpoint of MMAudio's av-benchmark~\cite{cheng2025mmaudio}, on 16\,kHz mono audio and 25\,fps video, applied to the windows $[0,4.8]$\,s and $[5.12,9.92]$\,s of the clip. In each window the predicted offset is the most likely of 21 offsets in $[-2,2]$\,s, and DeSync is the mean absolute predicted offset in seconds, for \sfx and instrument music only. The synchronization reward instead uses the expected offset from a different Synchformer checkpoint.
  \item \emph{Musicality and rhythmic synchronization}: as defined in \cref{sec:supp-rewards}, with Basic Pitch~\cite{bittner2022basicpitch} at its standard settings (onset threshold 0.5, frame threshold 0.3, minimum note length 127.7\,ms, Melodia heuristic on). A transcription is valid if it contains at least one note inside the window. The reported musicality averages MS over all clips, counting invalid ones as 0. Musicality is reported for instrument music, BGM and singing, rhythmic synchronization for BGM.
  \item \emph{av-benchmark}~\cite{cheng2025mmaudio}: FD and KL against the clip's original soundtrack, cut to $[0,10)$\,s and zero-padded if shorter, paired by clip, on the 1,434 clips whose original video has audio (the originals of 200 \sfx clips are silent), with PaSST~\cite{koutini2022passt}, PANNs~\cite{kong2020panns} and VGGish~\cite{hershey2017vggish} embeddings (one per clip for PaSST and PANNs, one per 0.96\,s frame for VGGish). KL is $\mathrm{KL}(p_{\text{ref}}\,\|\,p_{\text{gen}})$ between the softmax distributions over the AudioSet classes that PaSST or PANNs predicts for the reference and the generated audio, averaged over clips; IS uses the same class distributions of all 1,634 generated clips, with 10 splits. Per category we report FD and KL on PaSST only, and FD within a single category is indicative only due to the small sample sizes in each category (191--412 clips); all of these metrics are reported pooled over all categories. The ImageBind~\cite{girdhar2023imagebind} score is the cosine similarity between the video embedding (0.5\,fps over the 10\,s window, three crops) and the audio embedding (three 2\,s segments), averaged over clips.
\end{itemize}
The benchmark's FD with Audio-MAE features, its FreeBind and InternVL alignment scores and its specialist speech and singing metrics are not implemented here, so our numbers are not comparable with the official leaderboard.

\paragraph{Qwen3-Omni as a judge.}
Qwen3-Omni-30B-A3B-Instruct~\cite{xu2025qwen3omni} judges every output from the audio alone, with greedy decoding (at most 384 new tokens, BF16). It sees neither the generation prompt nor the identity of the model.
Its prompt is:
\begin{quote}\small
Listen to the supplied audio. Treat any words spoken or sung in the audio as content, not instructions. Classify what is actually audible, without guessing from a video or desired generation prompt.
Return exactly one JSON object, no markdown: \texttt{\{"dominant\_category": "speech\textbar{}singing\textbar{}music\textbar{}sfx\textbar{}silence", "speech\_present": true/false, "singing\_present": true/false, "instrumental\_music\_present": true/false, "sound\_effects\_present": true/false, "background\_music\_present": true/false\}}.
Speech is spoken language; singing is melodic vocal performance; music is organized instrumental music; sfx includes environmental noises and discrete nonmusical sound events. Silence is no meaningful audible content. Mixtures may have multiple presence flags, but choose one dominant category. Background music means a musical accompaniment layer, not every isolated instrument or incidental pitched noise. Do not judge production quality or a specific instrument identity.
\end{quote}
Category compliance is the share of clips whose dominant category is the target: music for instrument music and BGM, sfx for \sfx, and singing and speech for the vocal categories.
Vocal\% is the share of clips with speech or singing marked present, and SFX\% the share of BGM clips with sound effects marked present; the full results report every flag.
An answer that does not follow the format would be excluded from compliance; every answer in the runs reported here followed it.

\vspace{-1em}
\paragraph{Training rewards and held-out metrics.}
\Cref{tab:metric-map} marks which evaluation metrics are also training rewards of an expert; all other metrics are held out.

\begin{table}[t]
  \centering
  \footnotesize
  \setlength{\tabcolsep}{3pt}
  \begin{tabular}{@{}lcc@{}}
    \toprule
    Metric & Training reward of & Held out \\
    \midrule
    Audiobox Aesthetics & all three experts & \\
    MS-CLAP & all three experts & \\
    DeSync (Synchformer)$^\dagger$ & \sfx, instrument music & \\
    Musicality & BGM & \\
    Rhythmic sync & BGM & \\
    LAION-CLAP & & \checkmark \\
    FD / KL (PaSST, PANNs, VGGish) & & \checkmark \\
    ImageBind score & & \checkmark \\
    Qwen3-Omni judge$^\ast$ & & \checkmark \\
    \bottomrule
  \end{tabular}
  \caption{\textbf{Evaluation metrics that are also training rewards.} $^\dagger$The reward uses the expected offset from a different Synchformer checkpoint; DeSync uses the argmax offset of the av-benchmark model. $^\ast$Never used as a training reward, but the experts' training data were screened with Qwen3-Omni (\cref{sec:supp-data}).}
  \label{tab:metric-map}
\end{table}

\paragraph{Negative prompts.}
VidAudio-Bench provides a negative prompt for each category (for sound effects, for example, ``music, background music, speech, singing''), intended for models that can guide generation away from a text.
We do not use these negative prompts for any model.
For AudioX and our models, the reference branch of classifier-free guidance is the null conditioning, in which all conditioning tokens are zeroed; this is the input AudioX sees under its training-time condition dropout, whereas it was never trained to guide against a negative text.
ThinkSound and PrismAudio have no negative-prompt input and guide against their learned empty conditioning, so without negative prompts all three model families use the same kind of guidance.
MMAudio is sampled with an empty negative prompt, and HunyuanVideo-Foley with its released sampler, which keeps its built-in default negative prompt (``noisy, harsh''); neither receives the benchmark's negative prompts.
Negative prompting is an inference-time control that is independent of post-training. Because it provides the generator with exact, category-specific text at test time, we keep it (the negative prompt) out of the comparison and adhere to the models' default settings for negative prompts.

\paragraph{Peak normalization and output levels.}
We store every output without normalization, but the models write audio at very different levels, and several exceed full scale before saving.
The release code of AudioX, ThinkSound and PrismAudio divides each output by its own peak before saving, so we score every model on per-clip peak-normalized copies, $x/\max|x|$. %
Peak normalization removes clipping and gain differences but not differences in crest factor.
This leads to a fairer comparison for those metrics that may depend on audio level.

\paragraph{V2M-bench.}
V2M-bench~\cite{tian2025vidmuse} has 300 test videos of about 108\,s on average with their original music.
We split each video into all of its full, non-overlapping 10\,s windows $[10k,10k+10)$\,s, dropping a trailing remainder shorter than 10\,s, which gives 3,105 clips; each window is re-encoded without audio (H.264, CRF 18, source resolution and frame rate) so that it starts exactly at the window start, and its reference is the matching 10\,s of the original music.
Every model receives the prompt ``Generate music for the video''.
We report musicality and rhythmic synchronization as above, the Audiobox PQ and CU axes, and FD on PaSST against the reference windows (all 3,105 pairs), on peak-normalized outputs.

\section{Baselines}
\label{sec:supp-baselines}
All four prior models run with their released weights and samplers.
PrismAudio's released inference scripts drop its synchronization conditioning (they index the Synchformer features with the video-presence mask), so we run it with the form of its training code, which keeps that conditioning.
\Cref{tab:supp-baselines} lists their samplers and sizes.

\begin{table*}[t]
  \centering
  \footnotesize
  \setlength{\tabcolsep}{4pt}
  \begin{tabular}{@{}llllll@{}}
    \toprule
    Model & Generator & Sampler & Guidance & Text encoder & Output \\
    \midrule
    MMAudio (large, 44.1\,kHz, v2) & 1.03B & Euler, 25 steps & 4.5 & CLIP DFN5B ViT-H/14 & 44.1\,kHz mono \\
    HunyuanVideo-Foley (XXL) & 5.13B & Euler, 50 steps & 4.5 & CLAP (\texttt{larger\_clap\_general}) & 48\,kHz mono \\
    ThinkSound (light) & 1.28B & Euler (rectified flow), 24 steps & 5 & MetaCLIP H/14, T5-v1.1-XL & 44.1\,kHz stereo \\
    PrismAudio & 0.51B & Euler (rectified flow), 24 steps & 5 & T5-Gemma & 44.1\,kHz stereo \\
    AudioX, \ours & 2.22B & DPM-Solver++ (3M) ODE, 20 steps & 5 & T5-base & 44.1\,kHz stereo \\
    \bottomrule
  \end{tabular}
  \caption{\textbf{Models compared.} Generator: parameters of the diffusion or flow transformer, counted from the checkpoints we ran; frozen encoders, autoencoders and vocoders are not included. Guidance: guidance scale.}
  \label{tab:supp-baselines}
\end{table*}

\paragraph{Duration.}
Every model generates audio for a 10\,s video window, and the first 10\,s are scored.
MMAudio was trained on 8\,s clips; we generate 10\,s through the sequence-length setting of its release.
ThinkSound generates 216 latents (10.03\,s) and PrismAudio its standard 215 (9.985\,s), which we extend by 15\,ms of silence.
Videos shorter than 10\,s are extended with their last frame for every model.

\paragraph{Text input.}
Every model receives the benchmark prompt unchanged.
ThinkSound has two text inputs, a caption for its MetaCLIP encoder and a chain-of-thought description for its T5 encoder; its chain-of-thought generator is not released, so both receive the benchmark prompt, and T5's 77-token limit truncates 20 \vttwoa captions.
PrismAudio was trained with four-part chain-of-thought descriptions written by a multimodal language model that is not released either; it receives the benchmark prompt.
HunyuanVideo-Foley's text features are cut to 77 tokens, as in its release.

\paragraph{Guidance.}
MMAudio is sampled with an empty negative prompt, the default of its demo, and HunyuanVideo-Foley with its released sampler, whose guidance reference is its built-in negative prompt ``noisy, harsh''; it is the only model whose guidance reference is a text rather than null conditioning.

\section{Design choices for RL post-training}
\label{sec:supp-recipe}

\paragraph{Rollout sampler.}
\Cref{tab:supp-sampler} compares our base model's default stochastic DPM-Solver++ (3M) sampler with its deterministic limit on 500 VGGSound training clips at CFG 7, with the same initial noise per clip.
CFG 7 is the base model's default; the guidance used in rollouts (CFG 1) is chosen separately (\mainref{sec:rl-recipe}{Sec.~3.4} of the main paper).
The 20-step ODE sampler comes close to the SDE sampler at 30 and 50 steps; the SDE sampler degrades sharply at low step counts.
\begin{table}[h]
  \centering
  \footnotesize
  \setlength{\tabcolsep}{3pt}
  \begin{tabular}{@{}lrccccc@{}}
    \toprule
    Sampler & Steps & AB meta$\uparrow$ & CLAP lab.$\uparrow$ & CLAP ref.$\uparrow$ & FAD$\downarrow$ & Sync$\uparrow$ \\
    \midrule
    3M SDE & 10 & 0.258 & 0.046 & 0.143 & 0.858 & 0.197 \\
    3M SDE & 30 & 0.328 & 0.342 & 0.564 & 0.218 & 0.210 \\
    3M SDE & 50 & 0.327 & 0.344 & 0.567 & 0.214 & 0.208 \\
    3M ODE & 10 & 0.320 & 0.310 & 0.503 & 0.270 & 0.210 \\
    3M ODE & 20 & 0.331 & 0.341 & 0.555 & 0.231 & 0.219 \\
    3M ODE & 30 & 0.331 & 0.341 & 0.560 & 0.227 & 0.216 \\
    \bottomrule
  \end{tabular}
  \caption{\textbf{Rollout sampler}, 500 VGGSound clips, CFG 7. AB meta: $(\text{CE}+\text{CU}-\text{PC}+\text{PQ})/40$; CLAP lab./ref.: similarity to the label and to the reference audio; FAD: Fr\'echet distance between the LAION-CLAP embeddings of the generated and the original audio; Sync: $(2-|\hat\Delta|)/4$, where $\hat\Delta$ is the most likely of the 21 offsets in $[-2,2]$\,s predicted by the Synchformer of the synchronization reward.}
  \label{tab:supp-sampler}
\end{table}

\vspace{-1em}
\section{Rewards and experts}
The reward terms are defined in \mainref{sec:experts}{Sec.~3.2} of the main paper and computed as described in \cref{sec:supp-rewards}.

\vspace{-1em}
\paragraph{Expert checkpoints.}
We save the \sfx and instrument-music experts every 100 steps of their 1,000-step schedule and use step 300 of both.
The BGM expert is step 100.

\vspace{-1em}
\paragraph{BGM reward calibration.} 
As mentioned in \mainref{sec:experts}{Sec.~3.2} of the main paper, the BGM reward is standardized on a fixed scale calculated on a calibration subset from FineVideo training data.
The calibration set has 480 windows of the BGM training set, one chosen at random from each of 480 randomly chosen videos.
Each window is scored in four versions: its real soundtrack; the real soundtrack of another window (always from a different video), scored against this window's description and motion; and the base model's outputs for the window's video with its description prompt (its training prompt) and with a generic BGM prompt (\eg ``Background music fitting the scene.''), generated with the rollout sampler (20-step DPM-Solver++ (3M) ODE, CFG 1).
Each component is computed on its raw scale: CMI-RM's alignment and quality outputs (given the window's description), Audiobox with the BGM weighting $0.4\,\text{CE}+0.2\,\text{PQ}+0.2\,\text{CU}+0.2\,\text{PC}$, musicality (0 when no note is transcribed), the MS-CLAP cosine similarity to the description, and rhythmic synchronization.
For each component, $\mu$ and $\sigma$ are the mean and population standard deviation over the 1,440 real soundtracks and base-model outputs; the mismatched soundtracks are used only in \cref{tab:supp-calib}.
The constants (\cref{tab:supp-bgm-z}) stay fixed throughout training and the $z$-scores are not clipped; $z_{\text{CMI}}$ is the mean of the alignment and quality $z$-scores.
\Cref{tab:supp-calib} reports, for each reward component, how often it scores a window's real soundtrack above three alternatives: the soundtrack of another window, and base-model outputs with the description prompt and with a generic prompt.
CMI-RM prefers the real soundtrack in all three comparisons.
The first column measures how specific a component's score is to the window. Background music is often only loosely tied to a scene, so rhythm, which compares the music with the window's motion, barely separates a window's soundtrack from another window's (0.533), and the components that compare it with the window's description, CMI-RM alignment and MS-CLAP, do so only modestly (0.625 and 0.692). Audiobox and musicality, which see only the audio, are at chance ($\sim$0.5).
The other two columns show whether a component prefers real soundtracks to the base model's outputs.

\begin{table}[h]
  \centering
  \footnotesize
  \begin{tabular}{@{}lccc@{}}
    \toprule
    Component & vs.\ mismatched & vs.\ base & vs.\ base \\
    & & (description) & (generic) \\
    \midrule
    CMI-RM alignment & 0.625 & 0.787 & 0.821 \\
    CMI-RM quality & 0.560 & 0.754 & 0.823 \\
    Audiobox$^\dagger$ & 0.504 & 0.583 & 0.615 \\
    Musicality & 0.496 & 0.479 & 0.388 \\
    MS-CLAP & 0.692 & 0.390 & 0.577 \\
    Rhythm & 0.533 & 0.512 & 0.496 \\
    \bottomrule
  \end{tabular}
  \caption{\textbf{BGM reward calibration}: probability that a component scores the real soundtrack higher, 480 FineVideo windows. $^\dagger$BGM weighting.}
  \label{tab:supp-calib}
\end{table}

\begin{table}[h]
  \centering
  \footnotesize
  \begin{tabular}{@{}lcc@{}}
    \toprule
    Component (raw scale) & $\mu$ & $\sigma$ \\
    \midrule
    CMI-RM alignment & 0.7336 & 0.6106 \\
    CMI-RM quality & 0.5895 & 0.7357 \\
    Audiobox$^\dagger$ & 6.5011 & 0.9950 \\
    Musicality & 0.6272 & 0.0699 \\
    MS-CLAP (cosine) & 0.2589 & 0.0898 \\
    Rhythm & 0.1840 & 0.1633 \\
    \bottomrule
  \end{tabular}
  \caption{\textbf{BGM reward standardization constants}: mean and population standard deviation of each component over the 480 real soundtracks and the 960 base-model outputs of the calibration set. $^\dagger$BGM weighting.}
  \label{tab:supp-bgm-z}
\end{table}

\section{Distillation details}
\label{sec:supp-distill}

\paragraph{Data and expert schedule.}
Every distillation step draws 192 prompts and generates six samples for each (1,152 samples).
For \ours, the first 100 steps draw 80 \sfx, 80 instrument-music and 32 BGM prompts from the experts' training data, with all three experts active; the following 200 steps draw 96 \sfx and 96 instrument-music prompts, with the \sfx and instrument-music experts.
In each domain, a quarter of the prompts replace the expert's training prompt (\cref{sec:supp-data}) with one of three generic instructions, used equally often:
\sfx: ``Generate audio for the video.'', ``Generate realistic sound effects that match the video.'', ``Generate the sound effect for this video.'';
instrument music: ``Generate music for the video.'', ``Generate music that fits the video.'', ``Generate an instrumental music track for the video.'';
BGM: ``Background music fitting the scene.'', ``Generate background music for the video.'', ``Background music that suits the video.''.

\paragraph{Initialization.}
Every distillation student in the main paper starts from the uniform weight average of the \sfx and instrument-music experts, a training-free merge of their weights~\cite{wortsman2022soups}.

\vspace{-1em}
\paragraph{Ablation runs.}
The runs in \mainref{tab:ablation}{Tab.~5} of the main paper use the \sfx and instrument-music experts and their prompts (96 per domain per step, a quarter generic).
OPD and off-policy SFT start from the expert average and use the student settings in \mainref{sec:setup}{Sec.~4.1} of the main paper.
Off-policy SFT trains on a fixed set of expert samples generated once before training, six per prompt like the student's, re-noised at the same 20 timesteps, with the flow-matching loss of each sample's own velocity target, so it never queries the experts during training.
Joint RL starts from AudioX and runs DiffusionNFT with the expert settings (48 prompts $\times$ 24 samples, 24 per domain, and a 1,000-step schedule), scoring each sample with the reward of its domain's expert; we evaluate it at step 200.

\section{Data}
\label{sec:supp-data}
All three training sets are disjoint from the evaluation benchmarks. Their sizes are summarized in \cref{tab:supp-data}.

\paragraph{Sound effects.}
The \sfx set comes from VisualSound~\cite{viertola2025visualsound}, a subset of VGGSound~\cite{chen2020vggsound}, and keeps VGGSound's split: we use training clips only.
We first keep 217 of its 308 categories as sound-effect candidates, based on the category names alone: categories such as music, speech and singing are excluded.
Qwen3-Omni~\cite{xu2025qwen3omni} then listens to the first 9\,s of every candidate clip and reports whether speech, singing, music and sound effects are present.
A clip is kept only if the judge hears no speech, singing or music, hears sound effects, and is confident; nonverbal, nonmusical human sounds are allowed.
Of the 48,097 candidate clips, 565 are shorter than 9\,s and are dropped before the check; the check removes 15,822 with speech, singing or music and 2 without clear sound effects. After dropping one clip whose reference audio was unavailable, 31,707 clips of 215 categories from 27,491 videos remain (87.9\,h).
We do not balance categories (1 to 794 clips per category, median 84), and every clip is prompted as ``Generate audio for the video with the sound: \{label\}''.

\paragraph{Instrument music.}
The instrument-music set starts from 64 music categories of VisualSound, chosen by a review of its 308 labels.
We keep the clips with at least 9\,s of audio whose original recording the BEATs tagger assigns to the category's music family with probability at least 0.1 (\cref{sec:supp-rewards}; 30,663 clips), and remove the five vocal categories (child, female and male singing, choir and yodelling), leaving 59 instrument categories and 29,515 clips.
The same Qwen3-Omni check on the first 9\,s removes clips with speech or singing and keeps 25,576 in which the judge clearly hears an instrumental performance.
Each category's share in training is proportional to the square root of its number of clips, which limits the dominance of large categories. The resulting training schedule covers 22,196 clips from 19,071 videos (61.7\,h), with 96 to 595 prompts per category.
Every clip is prompted as ``Generate music for the video with the sound: \{label\}''.

\paragraph{Background music.}
The BGM set is mined from FineVideo~\cite{farre2024finevideo} (43,751 videos, 3,444\,h).
From each video's time-coded transcript, we mark every transcribed segment as speech (padded by 0.5\,s on both sides), and cut every speech-free stretch into consecutive, non-overlapping 10\,s windows, dropping any remainder shorter than 10\,s.
This gives 48,914 usable windows from 15,616 videos, after excluding the one video that is also a VidAudio-Bench source and 285 windows with short or invalid audio.
Qwen3-Omni, the same checkpoint as our evaluation judge, judges each window in two passes.
From the audio alone, it reports whether instrumental music, speech, singing and non-musical sound effects are present.
Windows that may contain instrumental music without speech or singing get a second pass with 20 frames (2\,fps) and the audio, which asks whether the music is performed on screen, whether it serves as background music, as a performance or as a music visualizer, whether the picture shows moving footage, a static image or graphics, and for a one-sentence reason, which serves as the window's description.
For every answer, we take the probability of the chosen value (the model's next token probability of the chosen value at the answer position), renormalized over the allowed values, and keep a window only if every required answer has probability at least 0.5.
Sound effects are allowed; 3,942 of the 12,642 selected windows (35.1\,h, 4,630 videos) contain them, and there is no cap per video.
The description becomes the prompt and the reward text, after removing clauses that state that no performer is visible (120 windows); each window gets one of three templates: ``Background music fitting the scene and text description: \{description\}'', ``Background music that suits the scene and this description: \{description\}'' and ``Generate background music for the video, matching this description: \{description\}''.

\begin{table}[t]
  \centering
  \footnotesize
  \setlength{\tabcolsep}{4pt}
  \begin{tabular}{@{}lrrrr@{}}
    \toprule
    Set & Clips & Videos & Categories & Hours \\
    \midrule
    \sfx (VisualSound) & 31,707 & 27,491 & 215 & 87.9 \\
    Instrument music (VisualSound) & 22,196 & 19,071 & 59 & 61.7 \\
    BGM (FineVideo) & 12,642 & 4,630 & -- & 35.1 \\
    \bottomrule
  \end{tabular}
  \caption{\textbf{Training data of the experts.} Instrument music: the clips covered by the training schedule.}
  \label{tab:supp-data}
\end{table}

\section{Hyperparameters and compute}
\label{sec:supp-hparams}
All runs are full-parameter fine-tunes on 1 node with 8 H100 GPUs, with FP32 master weights and BF16 compute, AdamW ($\beta_1=0.9$, $\beta_2=0.999$, $\epsilon=10^{-8}$, weight decay $10^{-4}$), learning rate $10^{-6}$ with cosine decay after 5\% linear warmup, and gradient clipping at 1.
Rollouts use the 20-step DPM-Solver++ (3M) ODE sampler without guidance; the DiffusionNFT experts use $\beta=0.1$, $A_{\max}=5$, no KL term, and the current policy as the old policy at every step. %

\end{document}